\documentclass[letterpaper]{article} %
\usepackage{aaai2027}  %
\usepackage[hyphens]{url}  %
\usepackage{graphicx} %
\usepackage{natbib}  %
\usepackage{caption} %
\usepackage{algorithm}
\usepackage{algorithmic}

\usepackage{newfloat}
\usepackage{listings}
\DeclareCaptionStyle{ruled}{labelfont=normalfont,labelsep=colon,strut=off} %
\floatstyle{ruled}
\newfloat{listing}{tb}{lst}{}
\floatname{listing}{Listing}

\usepackage{booktabs}

\usepackage{multirow}
\usepackage{amsmath}
\usepackage{amssymb}
\usepackage[table]{xcolor}
\usepackage{hhline}
\usepackage{arydshln}
\usepackage{subcaption}

\title{When Seeing Overrides Hearing: Mitigating Visual Dominance\\ and Cross-Modal Hallucination in Audio-Visual LLMs}

\author{
    Jung-Yeon Lee\textsuperscript{\rm 1}\footnote{Work done at Korea University.},
    Jae-Ho Lee\textsuperscript{\rm 2},
    Gyeong-Moon Park\textsuperscript{\rm 2}\corresponding
}

\affiliations{
    \textsuperscript{\rm 1}Inha University, Incheon, Republic of Korea\\
    \textsuperscript{\rm 2}Korea University, Seoul, Republic of Korea\\
    angel0308dl@gmail.com, \{jaeho-lee, gm-park\}@korea.ac.kr
}

\begin{document}

\maketitle

\begin{abstract}
Audio-Visual Large Language Models (AV-LLMs) have achieved strong performance across diverse audio-visual understanding tasks, yet remain prone to cross-modal hallucinations, where one modality improperly influences predictions about another and leads to incorrect outputs. Recent methods based on contrastive decoding mitigate such hallucinations by comparing predictions from multiple modality-specific branches. However, our empirical analysis shows that two limitations remain insufficiently addressed: modality attention imbalance and decoding-stage interference from the modality irrelevant to the user instruction. To address these limitations, we propose ABC (Attention Balancing and Cross-Modal Correction), a training-free decoding framework for AV-LLMs. ABC consists of two components. Inter-Modality Attention Balancing (IAB) reduces visual-audio attention imbalance by intervening in visual key representations, while Selective Cross-Modal Correction (SCMC) uses instruction-conditioned modality relevance and branch confidence to restore target-modality evidence and suppress non-target-modality interference during decoding. Extensive experiments on MMA-Bench and AVHBench with VideoLLaMA2-AV and video-SALMONN2+ demonstrate that ABC consistently outperforms state-of-the-art methods. Averaged across the evaluated settings, ABC improves the base models by 10.69 percentage points (pp) on MMA-Bench and by 3.37 pp in QA accuracy and 0.39 in GAVIE-A on AVHBench.
\end{abstract}

\begin{links}
    \link{Code}{https://github.com/KU-VGI/ABC}
\end{links}

\section{Introduction}
\label{sec:introduction}
Multimodal Large Language Models (MLLMs) \cite{alayrac2022flamingo, li2022blip, zhu2023minigpt4, liu2023visual, li2023blip, dai2023instructblip} have increasingly moved beyond text and image toward understanding richer multimodal inputs. Among them, Audio-Visual Large Language Models (AV-LLMs) \cite{chen2023vast, lyu2023macaw, zhang2023video, zhao2023chatbridge, chowdhury2024meerkat, ye2024cat, zhan2024anygpt, sun2024video, cheng2024videollama, han2024onellm, xu2025qwen2} extend this capability by jointly reasoning over synchronized video and audio, enabling applications such as video question answering, audio-visual captioning, and audio-visual scene understanding.

\begin{figure}[!t]
    \centering
    \includegraphics[width=\columnwidth]{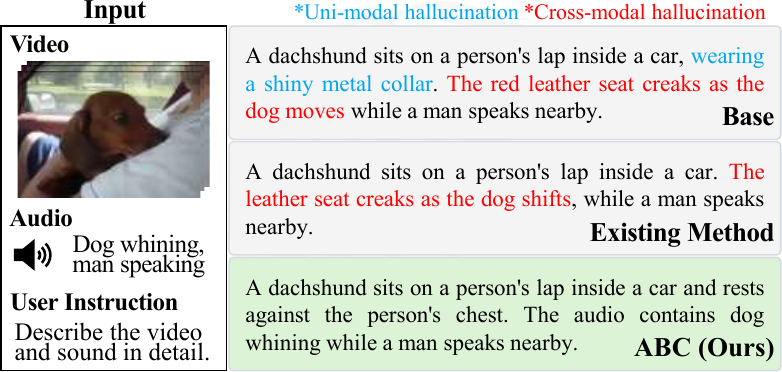}
    \caption{Examples of uni-modal and cross-modal hallucinations in VideoLLaMA2-AV. The base model hallucinates a visual attribute and infers an unsupported sound event from visual cues. The existing method removes the visual hallucination but retains the cross-modal one, whereas the proposed ABC mitigates both hallucination types and generates a description consistent with the audio-visual input.}
    \label{fig:motiv}
\end{figure}

Despite this progress, AV-LLMs remain prone to hallucinations, generating content unsupported by or inconsistent with the input~\cite{lee2024ced}. A challenging failure mode is \emph{cross-modal hallucination} \cite{sung2025avhbench, wang2025xmodbench, leng2026curse, chen2026some, zhang2026svhalluc}, where information from one modality improperly influences reasoning about another. Figure~\ref{fig:motiv} illustrates both uni-modal and cross-modal hallucinations. When asked to describe the video and audio, the base model produces a visual hallucination by describing the dog as ``wearing a shiny metal collar,'' although no such collar is visible. It also infers a nonexistent creaking sound from visual cues, claiming that ``The red leather seat creaks as the dog moves,'' even though the audio contains only dog whining and a man speaking. While the existing method \cite{chung2026mad} removes the unsupported visual attribute, it still retains the visually induced creaking sound. This example shows that reducing uni-modal hallucinations does not necessarily prevent cross-modal hallucinations caused by visual interference in audio reasoning.

A growing line of work has sought to mitigate such hallucinations through training-free decoding interventions. Contrastive Decoding (CD) \cite{li2023contrastive} is a representative paradigm that improves generation quality by contrasting predictions from an expert model and a degraded counterpart. Visual Contrastive Decoding (VCD) \cite{leng2024mitigating} extends this idea to vision-language models by contrasting predictions from the original and visually perturbed images, demonstrating its effectiveness in mitigating visual hallucinations. Building on this paradigm, recent studies have proposed modality-aware contrastive decoding strategies for AV-LLMs. AVCD \cite{jung2026avcd} performs attention-guided contrastive decoding with attentive masking, whereas MAD \cite{chung2026mad} adaptively weights modality-specific branches according to the model's estimated modality relevance. Although effective, these methods primarily refine the decoding process, leaving two key modality-level challenges insufficiently addressed.

\begin{figure}[!t]
    \centering

    \begin{subfigure}[t]{0.39\columnwidth}
        \centering
        \includegraphics[width=\linewidth]{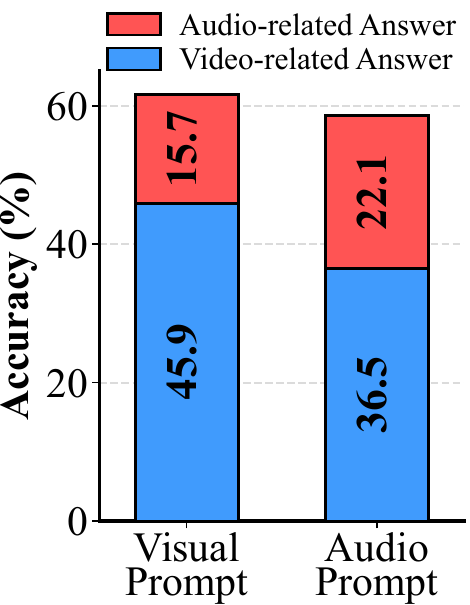}
        \caption{Answer distribution.}
        \label{fig:ex_visdom_a}
    \end{subfigure}
    \hfill
    \begin{subfigure}[t]{0.58\columnwidth}
        \centering
        \includegraphics[width=\linewidth]{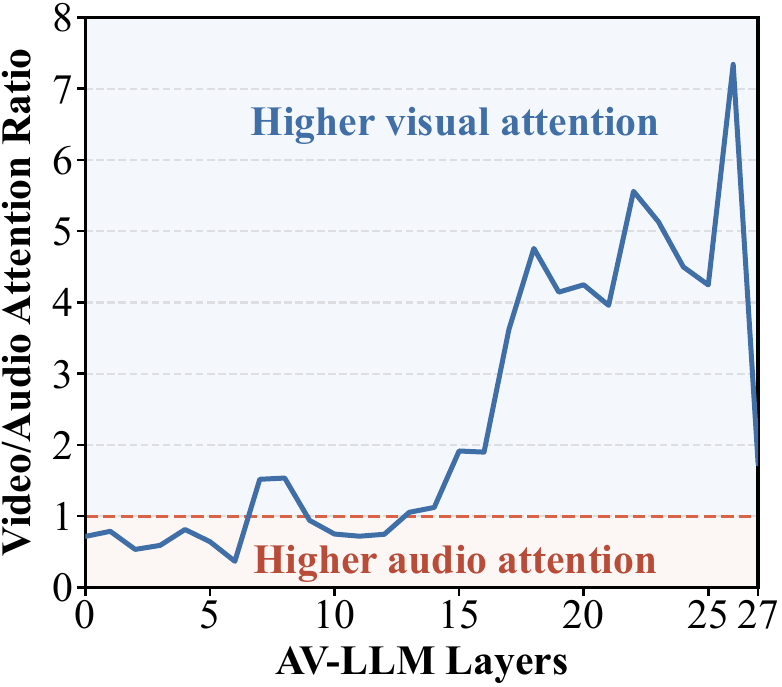}
        \caption{Layer-wise attention ratio.}
        \label{fig:ex_visdom_b}
    \end{subfigure}

    \caption{Visual attention imbalance and answer bias in AV-LLMs on misaligned MMA-Bench samples. (a) The model produces more video- than audio-related answers, regardless of the target modality. (b) Visual attention consistently exceeds audio attention, with the gap widening in deeper layers.}
    \label{fig:ex_visdom}
\end{figure}

\textbf{First, modality attention imbalance.} We empirically observe visual dominance under misaligned audio-visual inputs. As shown in Figure~\ref{fig:ex_visdom_a}, on misaligned samples from MMA-Bench, the model produces more video-related than audio-related answers, even when explicitly instructed to answer based on the audio modality. We further observe a similar imbalance in the model's internal attention allocation. Figure~\ref{fig:ex_visdom_b} shows that the average attention assigned to visual tokens generally exceeds that assigned to audio tokens, with the disparity becoming more pronounced in deeper transformer layers. These observations are consistent with recent mechanistic analyses showing that visual representations can dominate deeper layers and suppress audio representations, potentially due to vision-centric pretraining \cite{selvakumar2026audio}. 
Taken together, these findings suggest that effectively mitigating cross-modal hallucinations requires rebalancing attention across the visual and audio modalities.
\textbf{Second, cross-modal interference.} Depending on the user instruction, we refer to an instruction-relevant modality as the \emph{target modality} and an instruction-irrelevant modality as the \emph{non-target modality}. 
As formalized in Section~\ref{subsec:problem_formulation}, existing contrastive decoding methods adjust predictions using logit differences between modality-specific branches. 
However, each branch-level difference is scaled as a whole, without explicitly separating useful target-modality evidence from potentially interfering non-target-modality influence. 
Consequently, adjusting branch-level predictions may reinforce undesirable cross-modal influence along with useful modality-specific evidence.

To address these limitations, we propose \textbf{Attention Balancing and Cross-Modal Correction (ABC)}, a two-stage, training-free decoding framework for mitigating cross-modal hallucinations in AV-LLMs. The first stage, \textbf{Inter-Modality Attention Balancing (IAB)}, mitigates the modality attention imbalance by adjusting the average attention allocated to visual and audio tokens through key representation intervention. 
The second stage, \textbf{Selective Cross-Modal Correction (SCMC)}, preserves useful evidence from the target modality while suppressing interference introduced by the non-target modality. SCMC weights these corrections using the modality requirements of the user instruction and the confidence of each modality-specific branch. By jointly addressing inter-modality attention imbalance and decoding-stage cross-modal interference, ABC enables more reliable modality-specific reasoning without additional training.

Extensive experiments on AVHBench \cite{sung2025avhbench}, MMA-Bench \cite{chen2026some}, and MUSIC-AVQA \cite{li2022learning} demonstrate that ABC consistently outperforms existing decoding methods, substantially reducing cross-modal hallucinations across multiple AV-LLMs overall. Further analyses show that IAB effectively reduces the disparity between visual and audio attention, while SCMC suppresses the misleading influence of the non-target modality without discarding useful target-modality evidence. Our main contributions are summarized as follows:
\begin{itemize}
\item We empirically reveal a pronounced visual dominance in AV-LLMs at both the output and internal attention levels under controlled audio-visual misalignment, and identify two key limitations of existing audio-visual contrastive decoding methods: \emph{modality attention imbalance} and \emph{cross-modal interference}.

\item We propose \textbf{ABC (Attention Balancing and Cross-Modal Correction)}, a training-free two-stage decoding framework that combines \textbf{Inter-Modality Attention Balancing (IAB)}, which reduces the gap between visual and audio attention to mitigate visual dominance, and \textbf{Selective Cross-Modal Correction (SCMC)}, which leverages the modality requirements of the user instruction and the confidence of each modality-specific branch to restore useful target-modality evidence while suppressing non-target-modality interference during decoding.

\item We conduct extensive experiments on AVHBench, MMA-Bench, and MUSIC-AVQA, demonstrating that ABC consistently outperforms existing decoding methods across multiple AV-LLMs. Comprehensive analyses further validate the effectiveness of the proposed ABC.
\end{itemize}

\section{Related Work}
\label{sec:related_work}
\subsection{Audio-Visual Large Language Models}
Audio-visual large language models (AV-LLMs) \cite{chen2023vast, lyu2023macaw, zhang2023video, zhao2023chatbridge, cheng2024videollama, chowdhury2024meerkat, han2024onellm, ye2024cat, zhan2024anygpt, sun2024video, xu2025qwen2, xu2025qwen3} extend multimodal large language models \cite{alayrac2022flamingo, li2022blip, zhu2023minigpt4, liu2023visual, li2023blip, dai2023instructblip} by jointly modeling synchronized audio and visual inputs for unified multimodal reasoning. Benefiting from recent advances in multimodal instruction tuning, AV-LLMs have demonstrated impressive performance across diverse tasks, including audio-visual question answering, video understanding~\cite{lee2025disentangled}, video captioning, and multimodal dialogue~\cite{kim2026open}. Representative AV-LLMs, such as VideoLLaMA2-AV~\cite{cheng2024videollama} and video-SALMONN2+~\cite{tang2025video}, typically combine pretrained modality-specific encoders, such as CLIP~\cite{radford2021learning} or SigLIP~\cite{zhai2023sigmoid} for visual inputs and HuBERT~\cite{hsu2021hubert} or Whisper~\cite{radford2023robust} for audio inputs, with a shared large language model. This architecture projects modality-specific features into a common token space, enabling joint reasoning over complementary audio and visual information while preserving strong language-generation capabilities. These advances have improved multimodal perception and reasoning, making AV-LLMs a promising foundation for real-world applications.

Despite recent advances, AV-LLMs remain prone to \emph{cross-modal hallucinations}, in which information from one modality improperly influences reasoning about another. Recent studies \cite{sung2025avhbench,chen2026some} have shown that AV-LLMs often fail to rely on the modality relevant to the user instruction, especially when the audio and visual inputs conflict or are semantically misaligned. Motivated by these observations, we investigate cross-modal hallucinations from the complementary perspectives of inter-modality attention imbalance and decoding-stage interference.

\subsection{Mitigating Hallucinations in AV-LLMs}
Training-free decoding has emerged as an effective paradigm for mitigating hallucinations in multimodal large language models \cite{chuang2023dola, leng2024mitigating, huang2024opera, wan2025only, fang2025grounding, liu2024paying, jung2026fork, kang2025see, lee2026dare}. Building on this work, recent studies have extended contrastive decoding to AV-LLMs. AVCD \cite{jung2026avcd} reformulates contrastive decoding for trimodal inputs by identifying less dominant modalities from attention distributions, selectively masking informative tokens, and contrasting predictions from intact and masked inputs. It further introduces entropy-guided adaptive decoding to reduce unnecessary contrastive computation for high-confidence predictions. MAD \cite{chung2026mad} instead estimates whether a user instruction requires audio, video, or both, and uses the resulting modality probabilities to adaptively weight multiple contrastive decoding branches, enabling task-dependent modality utilization.

Although these methods demonstrate the effectiveness of modality-aware contrastive decoding, they primarily focus on refining branch construction and weighting, while two key challenges of cross-modal hallucination remain: structural imbalance in attention allocation across modalities and interference from the non-target modality during decoding. 
In contrast, ABC first adjusts inter-modality attention to alleviate modality dominance and subsequently performs selective cross-modal correction, jointly addressing attention imbalance and decoding-stage interference.

\begin{figure*}[t]
    \centering
    \includegraphics[width=\textwidth]{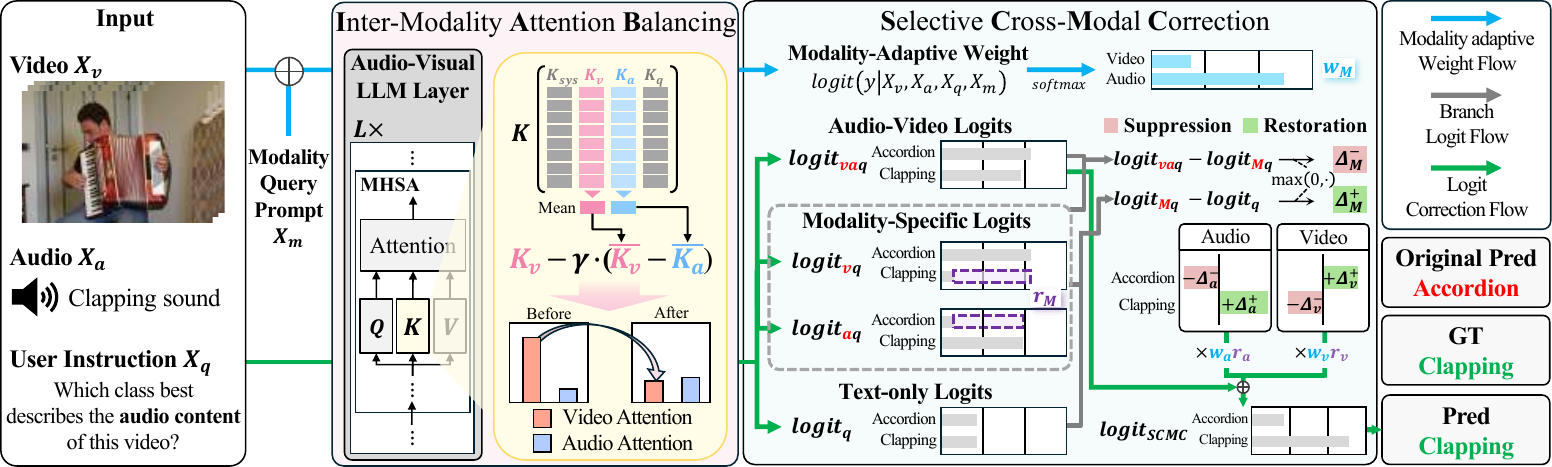}
    \caption{Overview of ABC. Given visual, audio, and textual inputs, Inter-Modality Attention Balancing (IAB) shifts visual key representations to reduce visual-audio attention imbalance. Selective Cross-Modal Correction (SCMC) then combines restoration and suppression terms computed from the audio-visual, modality-specific, and text-only branches. Each modality correction is weighted by instruction-conditioned relevance $w_M$ and branch confidence $r_M$. In the illustrated example, ABC suppresses visually induced interference and correctly predicts the audio event ``Clapping.''}
    \label{fig:overall}
\end{figure*}

\section{Method}
\label{sec:method}
\subsection{Problem Formulation}
\label{subsec:problem_formulation}

Given a video, audio, and a textual user instruction, an AV-LLM converts them into the visual token sequence $X_v=\{x_i^v\}_{i=1}^{n_v}$, the audio token sequence $X_a=\{x_i^a\}_{i=1}^{n_a}$, and the text token sequence $X_q=\{x_i^q\}_{i=1}^{n_q}$. Here, $i$ indexes the tokens, $x_i^v$, $x_i^a$, and $x_i^q$ denote the corresponding $i$-th tokens, and $n_v$, $n_a$, and $n_q$ denote the corresponding sequence lengths. Given these inputs and the previously generated tokens $y_{<t}$, the model assigns each candidate next token $y_t\in\mathcal{V}$ a pre-softmax logit $\ell_t(y_t)$, defined as
\begin{equation}
\ell_t(y_t)
=
\mathrm{logit}
\left(
y_t \mid X_v, X_a, X_q, y_{<t}
\right),
\label{eq:logit}
\end{equation}
where $\mathcal{V}$ denotes the vocabulary. Applying softmax over $\{\ell_t(y)\}_{y\in\mathcal{V}}$ yields the next-token distribution.

For AV-LLMs, contrastive decoding mitigates hallucinations by contrasting the logits from the original input with those from a modality-perturbed branch:
\begin{equation}
\hat{\ell}_t(y_t)
=
(1+\alpha)\ell_t(y_t)
-
\alpha\tilde{\ell}_t(y_t),
\label{eq:cd}
\end{equation}
where $\tilde{\ell}_t(y_t)$ denotes the logit from the modality-perturbed branch and $\alpha>0$ controls the contrastive strength. The branch is formed by masking out or degrading one modality, so the logit difference reflects the effect of its removal.

However, existing methods weight modality-specific logit differences using fixed or adaptive coefficients, without explicitly distinguishing target-modality evidence from non-target-modality influence. To separate useful evidence from potential cross-modal interference, we consider each modality $M\in\{a,v\}$ as the target modality and its complementary modality as the non-target modality. We denote the logits from the full audio-visual branch, the $M$-specific branch, and the text-only branch by $\mathrm{logit}_{vaq}$, $\mathrm{logit}_{Mq}$, and $\mathrm{logit}_{q}$, respectively. Comparing branches that differ by only one modality yields
\begin{align}
\delta_M^{\mathrm{target}}(y_t)
&=
\mathrm{logit}_{Mq}(y_t)-\mathrm{logit}_{q}(y_t),
\label{eq:target_effect}
\\
\delta_M^{\mathrm{non\text{-}target}}(y_t)
&=
\mathrm{logit}_{vaq}(y_t)-\mathrm{logit}_{Mq}(y_t).
\label{eq:nontarget_effect}
\end{align}
Eq.~(\ref{eq:target_effect}) captures the prediction change induced by adding the target modality to the text-only branch, whereas Eq.~(\ref{eq:nontarget_effect}) captures the additional prediction change induced by adding the complementary non-target modality while holding the target modality fixed. The former should be restored when useful, whereas the latter should be suppressed when it interferes with target-modality reasoning.

Without such role-specific control, interfering non-target influence may be reinforced together with useful target evidence. Moreover, these output-level interventions do not directly correct visual-audio attention imbalance. These limitations motivate ABC.

\subsection{Attention Balancing and Cross-Modal Correction (ABC)}
We propose \textbf{ABC} (\textbf{A}ttention \textbf{B}alancing and \textbf{C}ross-Modal Correction), a training-free decoding framework to mitigate cross-modal hallucinations in AV-LLMs. As illustrated in Figure~\ref{fig:overall}, ABC consists of two components: (i) \textit{Inter-Modality Attention Balancing (IAB)}, which adjusts cross-modal attention to alleviate modality dominance; and (ii) \textit{Selective Cross-Modal Correction (SCMC)}, which restores target-modality evidence and suppresses residual non-target-modality interference during decoding.

\subsubsection{Inter-Modality Attention Balancing.}

Inter-Modality Attention Balancing (IAB) alleviates visual-audio attention imbalance by selectively shifting the visual keys. This enables direct control of the pre-softmax attention scores assigned to visual tokens: for an attention query vector $\mathbf{q}$, adding an inter-modality shift $\Delta\mathbf{K}$ to a visual key changes its attention score by $\mathbf{q}^{\top}\Delta\mathbf{K}$, while leaving the scores of audio and text tokens unchanged.

At layer $l$, we derive an inter-modality shift from the difference between the token-averaged audio and visual keys:
\begin{equation}
\Delta\mathbf{K}^{(l)}
=
\bar{\mathbf{K}}_{A}^{(l)}
-
\bar{\mathbf{K}}_{V}^{(l)}
\in \mathbb{R}^{1\times d},
\label{eq:iab_shift}
\end{equation}
where $\bar{\mathbf{K}}_{A}^{(l)}$ and $\bar{\mathbf{K}}_{V}^{(l)}$ denote the audio and visual keys averaged over their respective modality tokens, and $d$ is the key dimension. This shift defines a balancing direction from the mean visual key toward the mean audio key.

We then apply this shift uniformly to all visual keys:
\begin{equation}
\mathbf{K}_{V}^{(l)\prime}
=
\mathbf{K}_{V}^{(l)}
+
\gamma\Delta\mathbf{K}^{(l)},
\label{eq:iab_update}
\end{equation}
where $\gamma$ controls the intervention strength. Applying the same shift to every visual key preserves their pairwise differences and induces a common offset in their attention scores. Thus, IAB adjusts attention to the visual modality without changing the relative ordering among visual tokens. 
IAB is applied only during the prefill stage.

\begin{table*}[!t]
\centering
\begin{tabular}{llccccccc}
\specialrule{0.8pt}{0pt}{0.8pt}

\multirow{3}{*}{\textbf{Backbone}} &
\multirow{3}{*}{\textbf{Method}} &
\multicolumn{4}{c}{\textbf{MMA-Bench}} &
\multicolumn{3}{c}{\textbf{AVHBench}} \\

\cmidrule(lr){3-6}
\cmidrule(lr){7-9}

& &
\multicolumn{2}{c}{Visual Prompt} &
\multicolumn{2}{c}{Audio Prompt} &
\multirow{2}{*}{V$\rightarrow$A} &
\multirow{2}{*}{A$\rightarrow$V} &
\multirow{2}{*}{A-V Cap.}  \\

\cmidrule(lr){3-4}
\cmidrule(lr){5-6}

& &
Align &
Misalign &
Align &
Misalign &
& & \\

\midrule

\multirow{4}{*}{VideoLLaMA2-AV}
& Base
& 67.63
& 45.86
& 40.75
& 22.15
& 79.00
& 79.23
& 4.05 \\
\noalign{\vskip -0.3pt}\cdashline{2-9}\noalign{\vskip 2.5pt} %

& AVCD
& 69.36
& 44.97
& 41.76
& 21.03
& 78.30
& \underline{80.19}
& 3.84 \\

& MAD
& \underline{72.83}
& \underline{61.97}
& \underline{47.25}
& \underline{29.08}
& \underline{80.26}
& 79.23
& \underline{4.26} \\

\hhline{~--------}
\rowcolor{lightgray!40}\cellcolor{white} & \textbf{ABC (Ours)}
& \textbf{81.94}
& \textbf{63.58}
& \textbf{47.83}
& \textbf{35.76}
& \textbf{82.14}
& \textbf{80.19}
& \textbf{4.43} \\

\hline

\multirow{4}{*}{video-SALMONN2+}
& Base
& 69.08
& 59.38
& 53.47
& 15.67
& 68.25
& \underline{75.70}
& \underline{5.09}\\
\noalign{\vskip -0.3pt}\cdashline{2-9}\noalign{\vskip 2.5pt} %

& AVCD 
& 69.08 
& 61.15
& \underline{53.58}
& 15.89
& 68.08
& 71.13
& 4.89\\

& MAD
& \underline{81.83}
& \underline{72.84}
& 52.60
& \underline{18.76}
& \underline{74.98}
& {75.53}
& 5.00 \\

\hhline{~--------}
\rowcolor{lightgray!40}\cellcolor{white} & \textbf{ABC (Ours)}
& \textbf{82.51}
& \textbf{74.61}
& \textbf{54.05}
& \textbf{19.21}
& \textbf{75.07}
& \textbf{78.26}
& \textbf{5.48}\\

\specialrule{0.8pt}{0pt}{0.8pt}
\end{tabular}

\caption{
Comparison with state-of-the-art hallucination mitigation methods across different AV-LLM backbones on MMA-Bench and AVHBench. The best and second-best results are highlighted in bold and underline, respectively.
}
\label{tab:main_results}
\end{table*}

\subsubsection{Selective Cross-Modal Correction.}
Although IAB mitigates modality attention imbalance, cross-modal interference may persist during decoding. As discussed in Section~\ref{subsec:problem_formulation}, existing methods weight branch-level signals as a whole, without separately controlling target- and non-target-modality effects. SCMC addresses this limitation by separately restoring target-modality evidence and suppressing non-target-modality influence. 
The visual-only branch reuses the IAB shift computed from the audio-visual branch, while the audio-only and text-only branches remain unchanged (see Suppl. Sec.~A.2).
The restoration and suppression terms are then defined as
\begin{align}
\Delta_M^{+}(y_t)
&=
\max\left(
0,
\delta_M^{\mathrm{target}}(y_t)
\right),
\label{eq:scmc_restoration}
\\
\Delta_M^{-}(y_t)
&=
\max\left(
0,
\delta_M^{\mathrm{non\text{-}target}}(y_t)
\right),
\label{eq:scmc_suppression}
\end{align}
respectively providing estimated signals for positive target-modality evidence and potential non-target-modality interference. The $\max(0,\cdot)$ operator retains only logit increases, enabling restoration of positive target-modality evidence and suppression of positive non-target-modality influence. Negative changes are discarded to avoid reversing the intended correction direction.

The correction strength should reflect both modality relevance and prediction certainty. Existing methods primarily use instruction-conditioned relevance, which indicates how relevant a modality is to the instruction but not how certain its current prediction is. Relying on relevance alone may therefore over-weight ambiguous branch signals. We address this by combining modality relevance with branch confidence.

Following MAD~\cite{chung2026mad}, we obtain an instruction-conditioned relevance factor $w_M$ for each modality $M\in\{a,v\}$. 
The relevance factors are normalized via softmax to reflect the relative importance of both modalities.
To estimate branch confidence, we use the prediction margin of the corresponding modality-specific branch. Let $\boldsymbol{\ell}_{M} = \{\mathrm{logit}_{Mq}(y)\}_{y\in\mathcal{V}}$ denote the next-token logit vector from the modality-specific branch, and let $\ell_{M}^{[1]} \ge \ell_{M}^{[2]}$ denote its two largest entries. The prediction margin is defined as
\begin{equation}
z_M
=
\ell_M^{[1]}
-
\ell_M^{[2]}.
\label{eq:prediction_margin}
\end{equation}

A larger margin indicates a more confident branch prediction. We map the margin to a confidence factor:
\begin{equation}
r_M
=
\sigma\left(
k(z_M-\tau)
\right),
\label{eq:confidence_factor}
\end{equation}
where $\tau$ is the confidence threshold, $k$ controls the transition sharpness, and $\sigma(\cdot)$ denotes the sigmoid function. 

The resulting correction weight combines instruction-conditioned modality relevance and branch confidence:
\begin{equation}
c_M
=
w_M r_M.
\label{eq:correction_weight}
\end{equation}

Finally, the weighted restoration and suppression terms are applied to the IAB-adjusted audio-visual logits:
\begin{equation}
\label{eq:scmc}
\begin{aligned}
\mathrm{logit}_{\mathrm{SCMC}}(y_t)
&=
\mathrm{logit}_{vaq}(y_t)
\\
&+
\underbrace{
c_a
\left(
\alpha_{\mathrm{res}}\Delta_a^{+}(y_t)
-
\alpha_{\mathrm{sup}}\Delta_a^{-}(y_t)
\right)
}_{\text{Audio Correction}}
\\
&+
\underbrace{
c_v
\left(
\beta_{\mathrm{res}}\Delta_v^{+}(y_t)
-
\beta_{\mathrm{sup}}\Delta_v^{-}(y_t)
\right)
}_{\text{Visual Correction}}.
\end{aligned}
\end{equation}
Here, $\alpha_{\mathrm{res}}$ and $\alpha_{\mathrm{sup}}$ control the restoration and suppression strengths of the audio correction, respectively, while $\beta_{\mathrm{res}}$ and $\beta_{\mathrm{sup}}$ play the corresponding roles for the visual correction. Each correction is independently modulated by its modality relevance and branch confidence before being combined with the audio-visual logits.
The complete algorithmic description of ABC is provided in Suppl. Sec.~A.2 (Algorithms~1 and~2).

\section{Experiments}
\label{sec:experiments}

\subsection{Experimental Setup} 
\label{subsec:experimental_setup}
\noindent \textbf{Models.} We conducted experiments on two widely used open-source AV-LLMs, VideoLLaMA2-AV \cite{cheng2024videollama} and video-SALMONN2+ \cite{tang2025video}. All experiments used the officially released checkpoints, without any additional training. Unless otherwise specified, we report results using VideoLLaMA2-AV as the default backbone.

\noindent \textbf{Baselines.} We compared ABC with the original decoding of each backbone and two representative training-free decoding methods for AV-LLMs. AVCD \cite{jung2026avcd} estimates modality dominance from attention distributions and applies contrastive decoding by masking informative tokens in less dominant modalities. MAD \cite{chung2026mad} first estimates the relevance of audio, visual, and joint audio-visual information to the given user instruction, and then uses these relevance scores to adaptively weight modality-specific contrastive decoding branches. We used the official implementations and hyperparameters of AVCD and MAD.

\noindent \textbf{Benchmarks.} We evaluated ABC on three complementary audio-visual benchmarks: AVHBench \cite{sung2025avhbench}, MMA-Bench \cite{chen2026some}, and MUSIC-AVQA \cite{li2022learning}. AVHBench specifically assesses cross-modal hallucinations through audio-driven visual hallucination, visual-driven audio hallucination, and audio-visual captioning tasks. MMA-Bench evaluates whether models can correctly reason over the queried modality under both aligned and misaligned audio-visual inputs. MUSIC-AVQA evaluates general audio-visual scene understanding and spatio-temporal reasoning through questions spanning audio, visual, and joint audio-visual information. 
Further dataset details are provided in Suppl. Sec.~B.1.

\noindent \textbf{Implementation Details.} IAB is applied to the visual keys of transformer layers 23--27 with $\gamma=2.0$ for VideoLLaMA2-AV and layers 29--31 with $\gamma=0.7$ for video-SALMONN2+. SCMC estimates the audio and visual modality weights $(w_a,w_v)$ following the modality self-assessment strategy of MAD~\cite{chung2026mad}. We set $(\tau,k)=(2.0,1.0)$ for both models. The hyperparameters $(\alpha_{\mathrm{sup}},\alpha_{\mathrm{res}},\beta_{\mathrm{sup}},\beta_{\mathrm{res}})$ are set to $(1.0,0.75,1.0,0.2)$ for VideoLLaMA2-AV and $(0.3, 1.2, 1.0, 1.2)$ for video-SALMONN2+. All experiments were conducted on a single NVIDIA GeForce RTX 4090 GPU with an AMD EPYC Genoa 9224 CPU.
See Suppl. Sec.~B.2--B.4 for implementation details,
evaluation protocols, and hyperparameter analyses.

\subsection{Experimental Results}
\label{subsec:experimental_results}
As shown in Table~\ref{tab:main_results}, ABC consistently outperforms existing training-free hallucination mitigation methods across MMA-Bench and AVHBench. On VideoLLaMA2-AV, ABC achieves the best results in all four MMA-Bench settings, with particularly large improvements over the base model under visual and audio misalignment (\textbf{+17.72} and \textbf{+13.61} pp, respectively). 
On video-SALMONN2+, ABC also achieves the best results in all four MMA-Bench settings, improving the base model by \textbf{15.23} pp under visual misalignment and by \textbf{3.54} pp under audio misalignment.
The consistent gains over AVCD and MAD indicate that jointly addressing modality attention imbalance and cross-modal interference is more effective than relying solely on contrastive decoding or branch-level reweighting. 
On AVHBench, ABC achieves the best results across both hallucination evaluation and audio-visual captioning tasks. 
In particular, ABC improves accuracy on visual-driven audio hallucination by 3.14 and 6.82 pp over VideoLLaMA2-AV and video-SALMONN2+, respectively, demonstrating its effectiveness in mitigating visual interference in audio reasoning.

\begin{table}[!t]
\centering
\setlength{\tabcolsep}{0.4mm}
\begin{tabular}{lcccccc}
\specialrule{0.8pt}{0pt}{0.8pt}
\multirow{2}{*}{\textbf{Method}} &
\multicolumn{2}{c}{Component} &
\multicolumn{2}{c}{Visual Prompt} &
\multicolumn{2}{c}{Audio Prompt} \\
\cmidrule(lr){2-3}
\cmidrule(lr){4-5}
\cmidrule(lr){6-7}
& IAB & SCMC & Align & Misalign & Align & Misalign \\
\hline
Base    &            &            & 67.63 & 45.86 & 40.75 & 22.15 \\
\noalign{\vskip -0.3pt}\cdashline{1-7}\noalign{\vskip 2.5pt} %
w/ IAB  & \checkmark &            & 74.86 & 51.23 & 45.52 & 29.53 \\
w/ SCMC &            & \checkmark & 71.24 & 56.29 & 43.35 & 31.57 \\
\hline
\rowcolor{lightgray!40}
\textbf{ABC (Ours)}
           & \checkmark & \checkmark
           & \textbf{81.94} & \textbf{63.58}
           & \textbf{47.83} & \textbf{35.76} \\
\specialrule{0.8pt}{0pt}{0.8pt}
\end{tabular}
\caption{Ablation study on MMA-Bench evaluating the individual and combined contributions of IAB and SCMC. Base denotes the standard decoding of VideoLLaMA2-AV, while ABC denotes the framework incorporating both components. The best results are highlighted in bold.}
\label{tab:ablation_mma}
\end{table}

\subsection{Ablation Studies and Analysis}
\label{subsec:ablation}
\noindent \textbf{Component-wise Effectiveness of ABC.} As shown in Table~\ref{tab:ablation_mma}, applying IAB or SCMC consistently improves performance across all MMA-Bench settings, validating their respective contributions. IAB yields broad gains by mitigating modality attention imbalance, while SCMC provides particularly large improvements on misaligned inputs by suppressing interference from the non-target modality. Combining both components achieves the best performance in every setting.
These results demonstrate the complementary roles of
IAB and SCMC in mitigating cross-modal hallucinations.

\begin{figure}[!t]
    \centering

    \begin{subfigure}[t]{0.52\columnwidth}
        \centering
        \includegraphics[width=\linewidth]{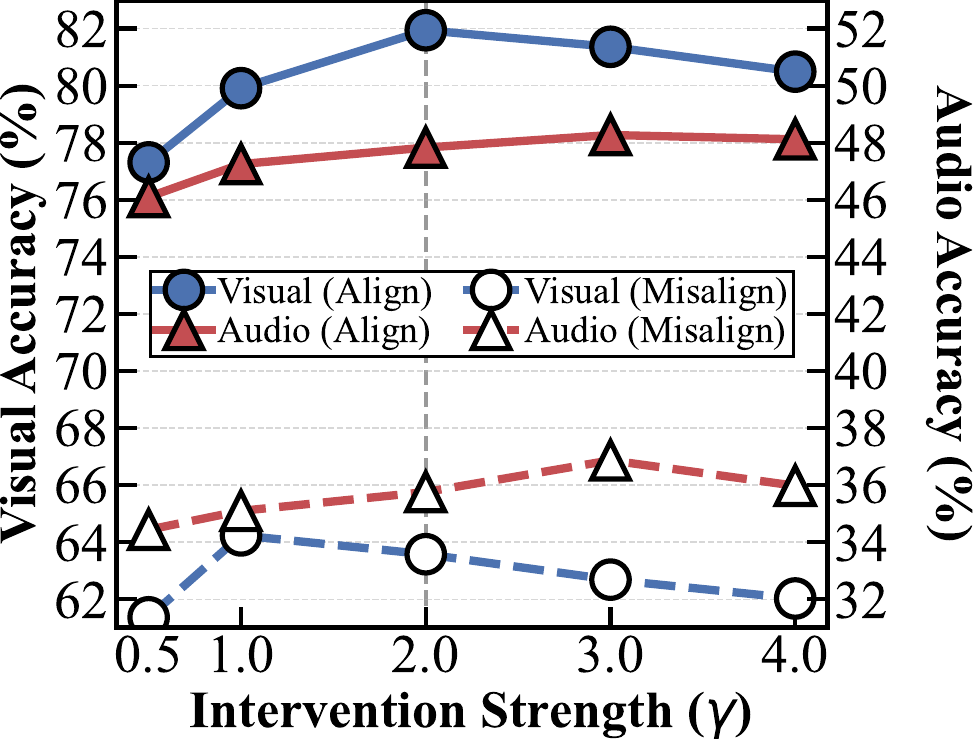}
        \caption{Effect of the intervention strength ($\gamma$) in IAB.}
        \label{fig:gamma_ablation}
    \end{subfigure}
    \hfill
    \begin{subfigure}[t]{0.47\columnwidth}
        \centering
        \includegraphics[width=\linewidth]{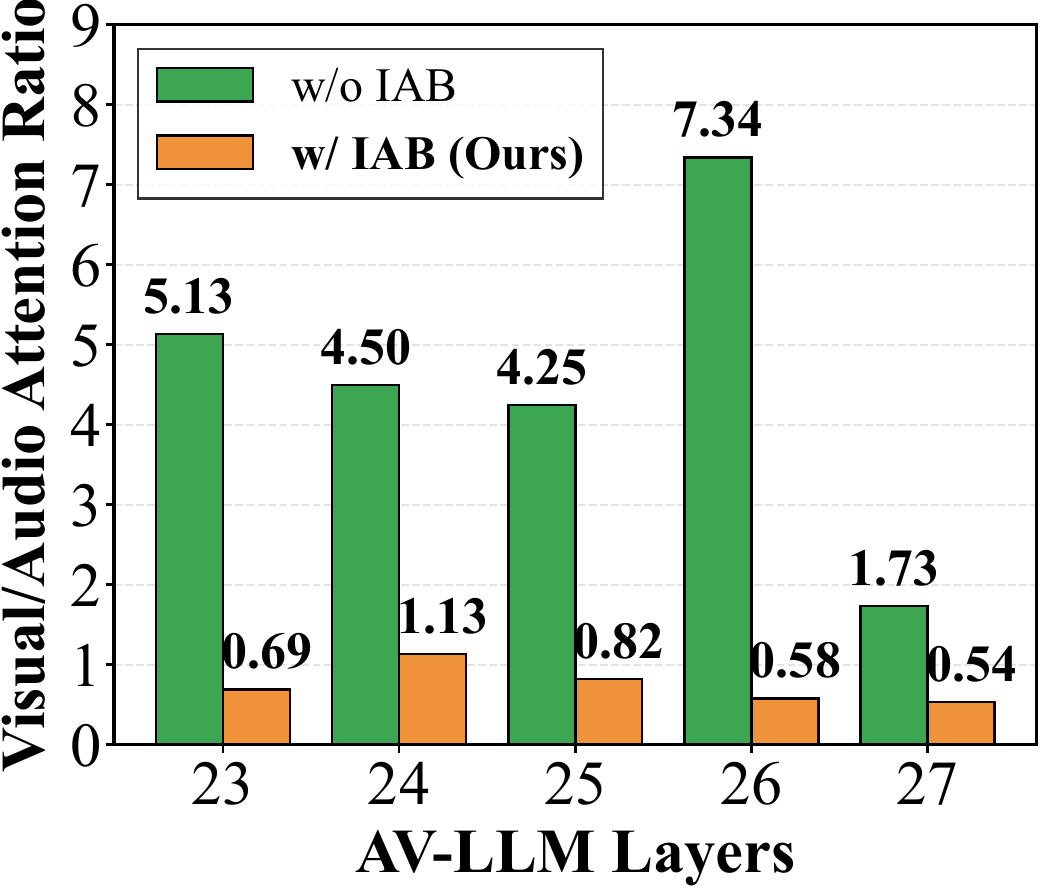}
        \caption{Effect of IAB on the visual/audio attention ratio.}
        \label{fig:iab_ablation}
    \end{subfigure}

    \caption{Analysis of Inter-Modality Attention Balancing (IAB). (a) Effect of the intervention strength $\gamma$ on visual- and audio-prompt accuracy on MMA-Bench using VideoLLaMA2-AV. We set $\gamma=2.0$ for all experiments. (b) Visual-to-audio attention ratio with and without IAB across the selected layers. IAB consistently lowers the ratio, indicating reduced visual dominance in attention allocation.}
    \label{fig:iab_analysis}
\end{figure}

\noindent\textbf{IAB Behavior and Intervention Settings.}
Figure~\ref{fig:gamma_ablation} shows the effect of the intervention strength $\gamma$, which scales the key correction vector. Increasing $\gamma$ improves performance on audio prompts, indicating that reducing visual dominance helps the model rely more on audio information. In contrast, stronger intervention degrades performance on visual prompts, suggesting that excessive correction may suppress visual evidence. We therefore set $\gamma=2.0$, which provides the best trade-off across the four settings.

To assess the effect of IAB on attention allocation, we measure the visual-to-audio attention ratio in the selected layers. As shown in Figure~\ref{fig:iab_ablation}, IAB consistently lowers this ratio, indicating reduced visual dominance.

Table~\ref{tab:iab_music}a shows that intervention in deeper layers yields higher average accuracy, with layers $23$--$27$ achieving the best performance. This result is consistent with the pronounced visual dominance observed in deeper layers (Figure~\ref{fig:ex_visdom_b}). Based on these analyses, we apply IAB to layers $23$--$27$ with $\gamma=2.0$ for VideoLLaMA2-AV. Further analyses of shift directions and attention ratios across backbones are provided in Suppl. Sec.~C.1.

\begin{table}[!t]
\centering
\setlength{\tabcolsep}{1.2mm}
\begin{tabular}{lccccc}
\specialrule{0.8pt}{0pt}{0.8pt}
\multirow{2}{*}{\textbf{Layer}} &
\multicolumn{2}{c}{Visual Prompt} &
\multicolumn{2}{c}{Audio Prompt} &
\multirow{2}{*}{{Avg. $\uparrow$}} \\
\cmidrule(lr){2-3}
\cmidrule(lr){4-5}
& Align & Misalign & Align & Misalign & \\
\hline
0--14         & 59.10 & 30.24 & 41.47 & 25.39 & 39.05 \\
14--23        & 64.88 & 26.49 & 44.08 & 40.40 & 43.96 \\
14--27        & 79.62 & 30.91 & \textbf{51.30} & \textbf{44.15} & 51.50 \\
\hline
\rowcolor{lightgray!40}
\textbf{23--27 (Ours)} & \textbf{81.94} & \textbf{63.58} & 47.83 & 35.76 & \textbf{57.28} \\
\specialrule{0.8pt}{0pt}{1.2pt}
\end{tabular}\\[1.5mm]

{(a) Layer-wise analysis of IAB on MMA-Bench}
\\[2.2mm]

\setlength{\tabcolsep}{3.0mm}
\begin{tabular}{cccc}
\specialrule{0.8pt}{0pt}{0.8pt}
Base & AVCD & MAD & \textbf{ABC (Ours)}\\
\hline
79.03 & 79.74 & 78.46 & \cellcolor{lightgray!40}\textbf{79.81}\\
\specialrule{0.8pt}{0pt}{0.8pt}
\end{tabular}
\\[1.5mm]
{(b) General audio-visual reasoning on MUSIC-AVQA}

\caption{(a) Effect of different intervention layer ranges for IAB on MMA-Bench. Applying IAB to later layers yields the highest average performance, particularly under visual misalignment. (b) Performance on MUSIC-AVQA, showing that ABC preserves general audio-visual question answering performance while mitigating cross-modal hallucinations.}
\label{tab:iab_music}
\end{table}

\noindent \textbf{General Audio-Visual Reasoning Performance.} To examine whether ABC preserves the general audio-visual reasoning ability of the backbone, we evaluate it on MUSIC-AVQA, a standard audio-visual question answering benchmark not specifically designed to measure hallucinations. As shown in Table~\ref{tab:iab_music}b, ABC achieves the highest MUSIC-AVQA accuracy among the compared methods. This result indicates that ABC mitigates cross-modal hallucinations without degrading general audio-visual reasoning performance.

\noindent \textbf{Ablation of SCMC Terms and Adaptive Factors.}
As shown in Table~\ref{tab:scmc_components}, removing the suppression term ($\Delta_M^{-}$) substantially degrades performance on misaligned prompts, although it improves some aligned settings. This result indicates that suppressing non-target-modality influence is particularly important under cross-modal conflict. Removing the restoration term ($\Delta_M^{+}$) also reduces performance in most settings, suggesting that reinforcing target-modality evidence provides benefits. Combining both terms achieves the highest average accuracy, demonstrating their complementary roles.

To assess the contribution of each adaptive factor, we independently set the relevance and confidence factors to $1.0$. Without the instruction-conditioned relevance factor ($w_M$), performance drops substantially on misaligned prompts, suggesting that modality relevance helps direct the correction under cross-modal conflict. Removing the confidence factor ($r_M$) also lowers the average accuracy, while removing both factors ($c_M=1$) causes a larger overall degradation, particularly on visually misaligned inputs. These results indicate that instruction-conditioned modality relevance and branch confidence provide complementary signals for adaptively weighting the SCMC corrections. Further analyses are provided in Suppl. Sec.~C.2.

\begin{figure}[!t]
    \centering
    \begin{subfigure}[b]{0.95\columnwidth}
        \centering
        \includegraphics[width=\columnwidth]{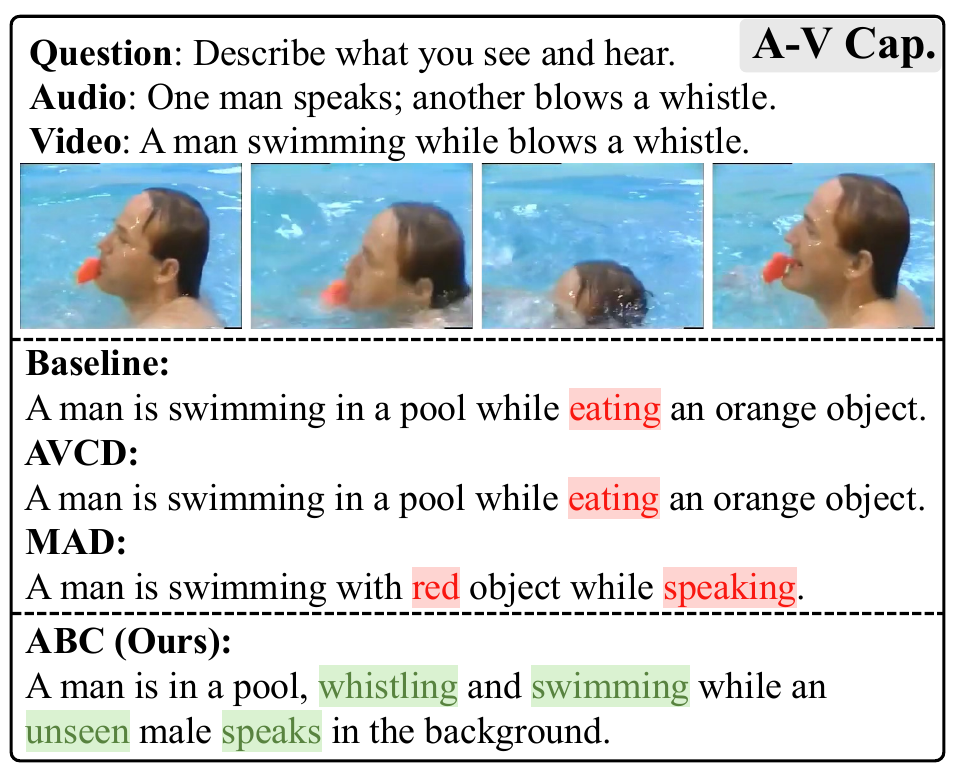} 
        \caption{Free-form audio-visual captioning.}
        \label{fig:qualitative_freeform}
    \end{subfigure}
    \begin{subfigure}[b]{0.95\columnwidth}
        \centering
        \includegraphics[width=\columnwidth]{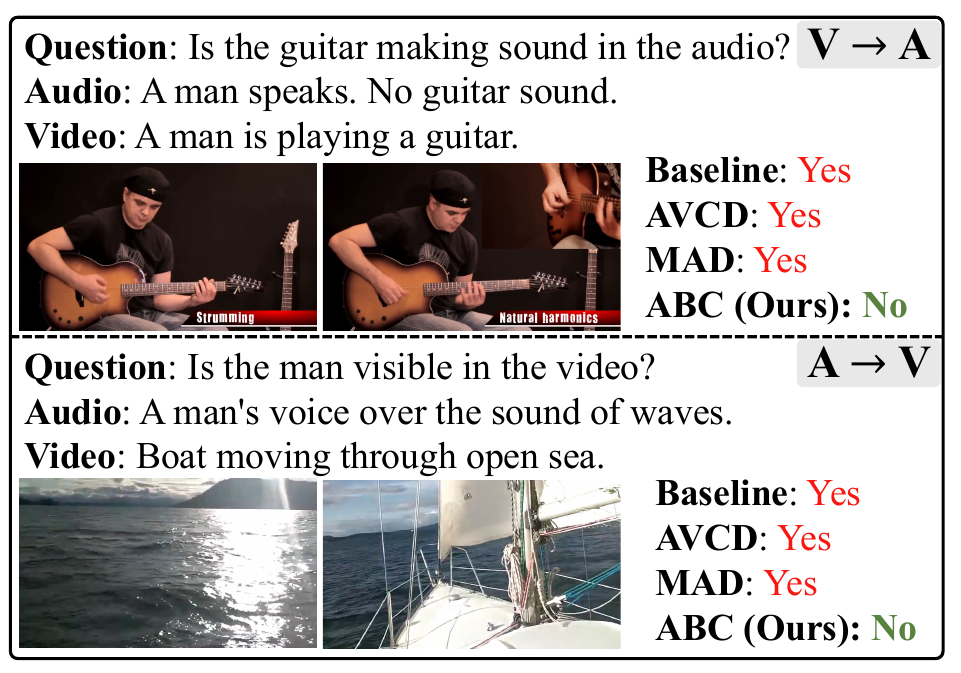}
        \caption{Cross-modal question answering.}
        \label{fig:qualitative_qa}
    \end{subfigure}
    \caption{Qualitative comparison on AVHBench using VideoLLaMA2-AV. (a) Free-form audio-visual captioning and (b) cross-modal QA under visual-to-audio and audio-to-visual interference. ABC avoids unsupported details and resolves conflicting cross-modal cues. Hallucinated and correct outputs are highlighted in red and green, respectively.}
    \label{fig:qualitative}
\end{figure}

\noindent \textbf{Qualitative Results.} In the free-form generation example in Figure~\ref{fig:qualitative_freeform}, the baseline and existing methods introduce unsupported audio or visual details, such as ``eating'', ``red'', and ``speaking''. In contrast, ABC generates a description that is more consistent with the given audio-visual content. The discriminative examples in Figure~\ref{fig:qualitative_qa} further show that ABC correctly resolves conflicting cross-modal cues that lead all competing methods to incorrect predictions. Additional qualitative examples are provided in Suppl. Sec.~C.4.

\begin{table}[!t]
\centering
\setlength{\tabcolsep}{0.5mm}
\begin{tabular}{lccccc}
\specialrule{0.8pt}{0pt}{0.8pt}
\multirow{2}{*}{\textbf{Method}} & \multicolumn{2}{c}{{Visual Prompt}} & \multicolumn{2}{c}{{Audio Prompt}} & \multirow{2}{*}{{Avg. $\uparrow$}} \\
\cmidrule(lr){2-3} \cmidrule(lr){4-5}
 & {Align} & {Misalign} & {Align} & {Misalign} & \\
\hline
w/o $\Delta_M^{-}$ & \textbf{86.99} & 17.44 & \textbf{56.07} & 18.98 & 44.87 \\
w/o $\Delta_M^{+}$ & 79.77 & 60.71 & 47.83 & 30.02 & 54.58 \\
w/o $w_M$ & 85.12 & 31.13 & 54.91 & 31.13 & 50.57 \\
w/o $r_M$ & 81.40 & 62.85 & 45.10 & 32.95 & 55.58 \\
w/o $c_M$ & 83.67 & 7.06 & 55.64 & \textbf{36.64} & 45.75 \\
\hline
\rowcolor{lightgray!40}
\textbf{ABC (Ours)} & 81.94 & \textbf{63.58} & 47.83 & 35.76 & \textbf{57.28} \\
\specialrule{0.8pt}{0pt}{0.8pt}
\end{tabular}
\caption{Ablation of SCMC components on MMA-Bench using VideoLLaMA2-AV. All variants use the same IAB setting ($\gamma=2.0$, layers 23--27). The complete SCMC performs best on average. The best results are highlighted in bold.}
\label{tab:scmc_components}
\end{table}

\section{Conclusion}
\label{sec:conclusion}
We presented ABC (Attention Balancing and Cross-Modal Correction), a training-free decoding framework for mitigating cross-modal hallucinations in audio-visual large language models. Our analysis revealed pronounced visual dominance at both the output and attention levels, highlighting two limitations of existing methods: inter-modality attention imbalance and decoding-stage interference from the non-target modality. To address these limitations, ABC combines Inter-Modality Attention Balancing (IAB), which reduces visual dominance through visual-key intervention, with Selective Cross-Modal Correction (SCMC), which uses instruction-conditioned modality relevance and branch confidence to restore target-modality evidence while suppressing non-target-modality influence. Extensive experiments on MMA-Bench and AVHBench showed that ABC consistently outperforms existing training-free methods, particularly under cross-modal conflict. Additional results on MUSIC-AVQA and two AV-LLM backbones further demonstrate that ABC preserves general audio-visual reasoning performance and transfers across different model architectures. Overall, ABC provides a practical approach to reliable audio-visual reasoning by jointly addressing attention imbalance and decoding-stage cross-modal interference. 

\section*{Acknowledgments}
This work was supported by the National Research Foundation of Korea (NRF) grant funded by the Korea government (MSIT) (RS-2026-25480253), and by the Institute of Information \& Communications Technology Planning \& Evaluation (IITP) grant funded by the Korea government (MSIT) (No.RS-2026-25507543, Development of AI Co-Scientist based on Scientific Causal World Model, 20\%, IITP-2026-RS-2026-25615490, AI Star Fellowship Support Program, Development of Semi-Supervised Learning Language Intelligence Technology and Korean Tutoring Service for Foreigners, under Grant 2019-0-00004, RS-2019-II190079, Artificial Intelligence Graduate School Program (Korea University), and RS-2024-00457882, AI Research Hub Project).

\bibliography{aaai2027}

@inproceedings{leng2024mitigating,
  title={Mitigating Object Hallucinations in Large Vision-Language Models through Visual Contrastive Decoding},
  author={Leng, Sicong and Zhang, Hang and Chen, Guanzheng and Li, Xin and Lu, Shijian and Miao, Chunyan and Bing, Lidong},
  booktitle={Proceedings of the IEEE/CVF Conference on Computer Vision and Pattern Recognition},
  pages={13872--13882},
  year={2024}
}

@article{cheng2024videollama,
  title={{VideoLLaMA} 2: Advancing Spatial-Temporal Modeling and Audio Understanding in {Video-LLMs}},
  author={Cheng, Zesen and Leng, Sicong and Zhang, Hang and Xin, Yifei and Li, Xin and Chen, Guanzheng and Zhu, Yongxin and Zhang, Wenqi and Luo, Ziyang and Zhao, Deli and others},
  journal={arXiv preprint arXiv:2406.07476},
  year={2024}
}

@article{xu2025qwen2,
  title={{Qwen2.5-Omni} Technical Report},
  author={Xu, Jin and Guo, Zhifang and He, Jinzheng and Hu, Hangrui and He, Ting and Bai, Shuai and Chen, Keqin and Wang, Jialin and Fan, Yang and Dang, Kai and others},
  journal={arXiv preprint arXiv:2503.20215},
  year={2025}
}

@inproceedings{selvakumar2026audio,
  title={Do Audio-Visual Large Language Models Really See and Hear?},
  author={Selvakumar, Ramaneswaran and Jayakumar, Kaousheik and Sakshi, S and Ghosh, Sreyan and Gao, Ruohan and Manocha, Dinesh},
  booktitle={Proceedings of the IEEE/CVF Conference on Computer Vision and Pattern Recognition},
  pages={5892--5902},
  year={2026}
}

@inproceedings{jung2026avcd,
  title={{AVCD}: Mitigating Hallucinations in Audio-Visual Large Language Models through Contrastive Decoding},
  author={Jung, Chaeyoung and Jang, Youngjoon and Chung, Joon Son},
  booktitle={Advances in Neural Information Processing Systems},
  volume={38},
  pages={63143--63174},
  year={2025}
}

@inproceedings{chung2026mad,
  title={{MAD}: Modality-Adaptive Decoding for Mitigating Cross-Modal Hallucinations in Multimodal Large Language Models},
  author={Chung, Sangyun and Kim, Se Yeon and Chee, Youngchae and Ro, Yong Man},
  booktitle={Proceedings of the IEEE/CVF Conference on Computer Vision and Pattern Recognition},
  pages={40175--40185},
  year={2026}
}

@inproceedings{chen2026some,
  title={Some Modalities Are More Equal Than Others: Decoding and Architecting Multimodal Integration in {MLLMs}},
  author={Chen, Tianle and Chakka, Chaitanya and Akula, Arjun Reddy and Thomas, Xavier and Ghadiyaram, Deepti},
  booktitle={Proceedings of the IEEE/CVF Conference on Computer Vision and Pattern Recognition},
  pages={2142--2151},
  year={2026}
}

@inproceedings{sung2025avhbench,
  title={{AVHBench}: A Cross-Modal Hallucination Benchmark for Audio-Visual Large Language Models},
  author={Sung-Bin, Kim and Hyun-Bin, Oh and Jung-Mok, Lee and Senocak, Arda and Chung, Joon Son and Oh, Tae-Hyun},
  booktitle={International Conference on Learning Representations},
  pages={24244--24271},
  year={2025}
}

@inproceedings{li2022learning,
  title={Learning to Answer Questions in Dynamic Audio-Visual Scenarios},
  author={Li, Guangyao and Wei, Yake and Tian, Yapeng and Xu, Chenliang and Wen, Ji-Rong and Hu, Di},
  booktitle={Proceedings of the IEEE/CVF Conference on Computer Vision and Pattern Recognition},
  pages={19108--19118},
  year={2022}
}

@inproceedings{alayrac2022flamingo,
  title={Flamingo: A Visual Language Model for Few-Shot Learning},
  author={Alayrac, Jean-Baptiste and Donahue, Jeff and Luc, Pauline and Miech, Antoine and Barr, Iain and Hasson, Yana and Lenc, Karel and Mensch, Arthur and Millican, Katherine and Reynolds, Malcolm and others},
  booktitle={Advances in Neural Information Processing Systems},
  volume={35},
  pages={23716--23736},
  year={2022}
}

@inproceedings{zhu2023minigpt4,
  title={{MiniGPT-4}: Enhancing Vision-Language Understanding with Advanced Large Language Models},
  author={Zhu, Deyao and Chen, Jun and Shen, Xiaoqian and Li, Xiang and Elhoseiny, Mohamed},
  booktitle={International Conference on Learning Representations},
  pages={18378--18394},
  year={2024}
}

@inproceedings{liu2023visual,
  title={Visual Instruction Tuning},
  author={Liu, Haotian and Li, Chunyuan and Wu, Qingyang and Lee, Yong Jae},
  booktitle={Advances in Neural Information Processing Systems},
  volume={36},
  pages={34892--34916},
  year={2023}
}

@inproceedings{li2022blip,
  title={{BLIP}: Bootstrapping Language-Image Pre-training for Unified Vision-Language Understanding and Generation},
  author={Li, Junnan and Li, Dongxu and Xiong, Caiming and Hoi, Steven},
  booktitle={International Conference on Machine Learning},
  pages={12888--12900},
  year={2022}
}

@inproceedings{li2023blip,
  title={{BLIP-2}: Bootstrapping Language-Image Pre-training with Frozen Image Encoders and Large Language Models},
  author={Li, Junnan and Li, Dongxu and Savarese, Silvio and Hoi, Steven},
  booktitle={International Conference on Machine Learning},
  pages={19730--19742},
  year={2023}
}

@inproceedings{dai2023instructblip,
  title={{InstructBLIP}: Towards General-Purpose Vision-Language Models with Instruction Tuning},
  author={Dai, Wenliang and Li, Junnan and Li, Dongxu and Tiong, Anthony Meng Huat and Zhao, Junqi and Wang, Weisheng and Li, Boyang and Fung, Pascale and Hoi, Steven},
  booktitle={Advances in Neural Information Processing Systems},
  volume={36},
  pages={49250--49267},
  year={2023}
}

@inproceedings{chen2023vast,
  title={{VAST}: A Vision-Audio-Subtitle-Text Omni-Modality Foundation Model and Dataset},
  author={Chen, Sihan and Li, Handong and Wang, Qunbo and Zhao, Zijia and Sun, Mingzhen and Zhu, Xinxin and Liu, Jing},
  booktitle={Advances in Neural Information Processing Systems},
  volume={36},
  pages={72842--72866},
  year={2023}
}

@inproceedings{chowdhury2024meerkat,
  title={Meerkat: Audio-Visual Large Language Model for Grounding in Space and Time},
  author={Chowdhury, Sanjoy and Nag, Sayan and Dasgupta, Subhrajyoti and Chen, Jun and Elhoseiny, Mohamed and Gao, Ruohan and Manocha, Dinesh},
  booktitle={European Conference on Computer Vision},
  pages={52--70},
  year={2024}
}

@inproceedings{han2024onellm,
  title={{OneLLM}: One Framework to Align All Modalities with Language},
  author={Han, Jiaming and Gong, Kaixiong and Zhang, Yiyuan and Wang, Jiaqi and Zhang, Kaipeng and Lin, Dahua and Qiao, Yu and Gao, Peng and Yue, Xiangyu},
  booktitle={Proceedings of the IEEE/CVF Conference on Computer Vision and Pattern Recognition},
  pages={26584--26595},
  year={2024}
}

@article{lyu2023macaw,
  title={{Macaw-LLM}: Multi-Modal Language Modeling with Image, Audio, Video, and Text Integration},
  author={Lyu, Chenyang and Wu, Minghao and Wang, Longyue and Huang, Xinting and Liu, Bingshuai and Du, Zefeng and Shi, Shuming and Tu, Zhaopeng},
  journal={arXiv preprint arXiv:2306.09093},
  year={2023}
}

@inproceedings{ye2024cat,
  title={{CAT}: Enhancing Multimodal Large Language Model to Answer Questions in Dynamic Audio-Visual Scenarios},
  author={Ye, Qilang and Yu, Zitong and Shao, Rui and Xie, Xinyu and Torr, Philip and Cao, Xiaochun},
  booktitle={European Conference on Computer Vision},
  pages={146--164},
  year={2024}
}

@inproceedings{zhan2024anygpt,
  title={{AnyGPT}: Unified Multimodal {LLM} with Discrete Sequence Modeling},
  author={Zhan, Jun and Dai, Junqi and Ye, Jiasheng and Zhou, Yunhua and Zhang, Dong and Liu, Zhigeng and Zhang, Xin and Yuan, Ruibin and Zhang, Ge and Li, Linyang and others},
  booktitle={Proceedings of the 62nd Annual Meeting of the Association for Computational Linguistics (Volume 1: Long Papers)},
  pages={9637--9662},
  year={2024}
}

@inproceedings{zhang2023video,
  title={{Video-LLaMA}: An Instruction-Tuned Audio-Visual Language Model for Video Understanding},
  author={Zhang, Hang and Li, Xin and Bing, Lidong},
  booktitle={Proceedings of the 2023 Conference on Empirical Methods in Natural Language Processing: System Demonstrations},
  pages={543--553},
  year={2023}
}

@article{zhao2023chatbridge,
  title={{ChatBridge}: Bridging Modalities with Large Language Model as a Language Catalyst},
  author={Zhao, Zijia and Guo, Longteng and Yue, Tongtian and Chen, Sihan and Shao, Shuai and Zhu, Xinxin and Yuan, Zehuan and Liu, Jing},
  journal={arXiv preprint arXiv:2305.16103},
  year={2023}
}

@inproceedings{sun2024video,
  title={{video-SALMONN}: Speech-Enhanced Audio-Visual Large Language Models},
  author={Sun, Guangzhi and Yu, Wenyi and Tang, Changli and Chen, Xianzhao and Tan, Tian and Li, Wei and Lu, Lu and Ma, Zejun and Wang, Yuxuan and Zhang, Chao},
  booktitle={International Conference on Machine Learning},
  pages={47198--47217},
  year={2024}
}

@article{tang2025video,
  title={{video-SALMONN} 2: Caption-Enhanced Audio-Visual Large Language Models},
  author={Tang, Changli and Li, Yixuan and Yang, Yudong and Zhuang, Jimin and Sun, Guangzhi and Li, Wei and Ma, Zejun and Zhang, Chao},
  journal={arXiv preprint arXiv:2506.15220},
  year={2025}
}

@inproceedings{chuang2023dola,
  title={{DoLa}: Decoding by Contrasting Layers Improves Factuality in Large Language Models},
  author={Chuang, Yung-Sung and Xie, Yujia and Luo, Hongyin and Kim, Yoon and Glass, James R and He, Pengcheng},
  booktitle={International Conference on Learning Representations},
  pages={54158--54183},
  year={2024}
}

@inproceedings{huang2024opera,
  title={{OPERA}: Alleviating Hallucination in Multi-Modal Large Language Models via Over-Trust Penalty and Retrospection-Allocation},
  author={Huang, Qidong and Dong, Xiaoyi and Zhang, Pan and Wang, Bin and He, Conghui and Wang, Jiaqi and Lin, Dahua and Zhang, Weiming and Yu, Nenghai},
  booktitle={Proceedings of the IEEE/CVF Conference on Computer Vision and Pattern Recognition},
  pages={13418--13427},
  year={2024}
}

@inproceedings{wan2025only,
  title={{ONLY}: One-Layer Intervention Sufficiently Mitigates Hallucinations in Large Vision-Language Models},
  author={Wan, Zifu and Zhang, Ce and Yong, Silong and Ma, Martin Q. and Stepputtis, Simon and Morency, Louis-Philippe and Ramanan, Deva and Sycara, Katia and Xie, Yaqi},
  booktitle={Proceedings of the IEEE/CVF International Conference on Computer Vision},
  pages={3225--3234},
  year={2025}
}

@inproceedings{fang2025grounding,
  title={Grounding Language with Vision: A Conditional Mutual Information Calibrated Decoding Strategy for Reducing Hallucinations in {LVLMs}},
  author={Fang, Hao and Zhou, Changle and Kong, Jiawei and Gao, Kuofeng and Chen, Bin and Liang, Tao and Ma, Guojun and Xia, Shu-Tao},
  booktitle={Advances in Neural Information Processing Systems},
  volume={38},
  pages={105233--105258},
  year={2025}
}

@inproceedings{li2023contrastive,
  title={Contrastive Decoding: Open-Ended Text Generation as Optimization},
  author={Li, Xiang Lisa and Holtzman, Ari and Fried, Daniel and Liang, Percy and Eisner, Jason and Hashimoto, Tatsunori B and Zettlemoyer, Luke and Lewis, Mike},
  booktitle={Proceedings of the 61st Annual Meeting of the Association for Computational Linguistics (Volume 1: Long Papers)},
  pages={12286--12312},
  year={2023}
}

@inproceedings{radford2021learning,
  title={Learning Transferable Visual Models from Natural Language Supervision},
  author={Radford, Alec and Kim, Jong Wook and Hallacy, Chris and Ramesh, Aditya and Goh, Gabriel and Agarwal, Sandhini and Sastry, Girish and Askell, Amanda and Mishkin, Pamela and Clark, Jack and others},
  booktitle={International Conference on Machine Learning},
  pages={8748--8763},
  year={2021}
}

@inproceedings{zhai2023sigmoid,
  title={Sigmoid Loss for Language Image Pre-Training},
  author={Zhai, Xiaohua and Mustafa, Basil and Kolesnikov, Alexander and Beyer, Lucas},
  booktitle={Proceedings of the IEEE/CVF International Conference on Computer Vision},
  pages={11975--11986},
  year={2023}
}

@article{hsu2021hubert,
  title={{HuBERT}: Self-Supervised Speech Representation Learning by Masked Prediction of Hidden Units},
  author={Hsu, Wei-Ning and Bolte, Benjamin and Tsai, Yao-Hung Hubert and Lakhotia, Kushal and Salakhutdinov, Ruslan and Mohamed, Abdelrahman},
  journal={IEEE/ACM Transactions on Audio, Speech, and Language Processing},
  volume={29},
  pages={3451--3460},
  year={2021}
}

@inproceedings{radford2023robust,
  title={Robust Speech Recognition via Large-Scale Weak Supervision},
  author={Radford, Alec and Kim, Jong Wook and Xu, Tao and Brockman, Greg and McLeavey, Christine and Sutskever, Ilya},
  booktitle={International Conference on Machine Learning},
  pages={28492--28518},
  year={2023}
}

@inproceedings{zhang2026svhalluc,
  title={{SVHalluc}: Benchmarking Speech-Vision Hallucination in Audio-Visual Large Language Models},
  author={Zhang, Chenshuang and Kim, Kyeong Seon and Liu, Chengxin and Oh, Tae-Hyun},
  booktitle={Proceedings of the IEEE/CVF Conference on Computer Vision and Pattern Recognition},
  pages={25304--25314},
  year={2026}
}

@inproceedings{wang2025xmodbench,
  title={{XModBench}: Benchmarking Cross-Modal Capabilities and Consistency in Omni-Language Models},
  author={Wang, Xingrui and Liu, Jiang and Huang, Chao and Yu, Xiaodong and Wang, Ze and Sun, Ximeng and Wu, Jialian and Yuille, Alan and Barsoum, Emad and Liu, Zicheng},
  booktitle={International Conference on Learning Representations},
  pages={19508--19521},
  year={2026}
}

@inproceedings{leng2026curse,
  title={The Curse of Multi-Modalities: Evaluating Hallucinations of Large Multimodal Models across Language, Visual, and Audio},
  author={Leng, Sicong and Xing, Yun and Cheng, Zesen and Zhou, Yang and Zhang, Hang and Li, Xin and Zhao, Deli and Lu, Shijian and Miao, Chunyan and Bing, Lidong},
  booktitle={Advances in Neural Information Processing Systems},
  volume={38},
  year={2025}
}

@article{xu2025qwen3,
  title={{Qwen3-Omni} Technical Report},
  author={Xu, Jin and Guo, Zhifang and Hu, Hangrui and Chu, Yunfei and Wang, Xiong and He, Jinzheng and Wang, Yuxuan and Shi, Xian and He, Ting and Zhu, Xinfa and others},
  journal={arXiv preprint arXiv:2509.17765},
  year={2025}
}

@inproceedings{liu2024paying,
  title={Paying More Attention to Image: A Training-Free Method for Alleviating Hallucination in {LVLMs}},
  author={Liu, Shi and Zheng, Kecheng and Chen, Wei},
  booktitle={European Conference on Computer Vision},
  pages={125--140},
  year={2024}
}

@inproceedings{jung2026fork,
  title={Fork-Merge Decoding: Enhancing Multimodal Understanding in Audio-Visual Large Language Models},
  author={Jung, Chaeyoung and Jang, Youngjoon and Choi, Jongmin and Chung, Joon Son},
  booktitle={Findings of the Association for Computational Linguistics: EMNLP 2026},
  pages={29610--29629},
  year={2026}
}

@inproceedings{kang2025see,
  title={See What You Are Told: Visual Attention Sink in Large Multimodal Models},
  author={Kang, Seil and Kim, Jinyeong and Kim, Junhyeok and Hwang, Seong Jae},
  booktitle={International Conference on Learning Representations},
  pages={87676--87703},
  year={2025}
}

@inproceedings{lee2026dare,
  title={{DARE} to Mitigate Hallucination: Dual-Path Auto-Regressive-Aware Editing},
  author={Lee, Jae-Ho and Lee, Jeong-Eun and Park, Gyeong-Moon},
  booktitle={European Conference on Computer Vision},
  pages={356--373},
  year={2026}
}

@inproceedings{kim2026open,
  title={Open Your Model's Eyes: Video and Context-Aware Multimodal Backchannel Prediction},
  author={Kim, Min-Jae and Moon, Jun-Yeong and Sung, Mujeen and Park, Gyeong-Moon},
  booktitle={Proceedings of the 64th Annual Meeting of the Association for Computational Linguistics (Volume 1: Long Papers)},
  pages={3738--3755},
  year={2026}
}

@inproceedings{lee2025disentangled,
  title={Disentangled Concepts Speak Louder Than Words: Explainable Video Action Recognition},
  author={Lee, Jongseo and Lee, Wooil and Park, Gyeong-Moon and Kim, Seong Tae and Choi, Jinwoo},
  booktitle={Advances in Neural Information Processing Systems},
  volume={38},
  pages={114054--114073},
  year={2025}
}

@inproceedings{lee2024ced,
  title={{CED}: Comparing Embedding Differences for Detecting Out-of-Distribution and Hallucinated Text},
  author={Lee, Hakyung and Park, Keon-Hee and Byun, Hoyoon and Yeom, Jeyoon and Kim, Jihee and Park, Gyeong-Moon and Song, Kyungwoo},
  booktitle={Findings of the Association for Computational Linguistics: EMNLP 2024},
  pages={14866--14882},
  year={2024}
}

\twocolumn[{\centering{\LARGE\bfseries Supplementary Materials}\par\vspace{1.5em}}]

\renewcommand{\algorithmiccomment}[1]{\hfill $\triangleright$ \textit{#1}}
\setcounter{secnumdepth}{2} %
\renewcommand{\thesection}{\Alph{section}}
\setcounter{section}{0}

\newcounter{tocmain}
\newcounter{tocsub}[tocmain]

\renewcommand{\thetocmain}{\Alph{tocmain}}
\renewcommand{\thetocsub}{\thetocmain.\arabic{tocsub}}

\newcommand{\TOCMain}[2]{%
  \refstepcounter{tocmain}%
  \setcounter{tocsub}{0}%
  \noindent
  \textbf{\thetocmain. #2}\dotfill\pageref{#1}\par
}

\newcommand{\TOCSub}[2]{%
  \refstepcounter{tocsub}%
  \noindent
  \hspace*{1.5em}%
  \thetocsub\ #2\dotfill\pageref{#1}\par
}

\newcommand{\TOCNew}{\vspace{0.1em}}

\noindent In this Supplementary Materials, we provide additional details and further analysis on the proposed \textbf{ABC} as follows:

\vspace{0.5em}
\noindent
\TOCMain{sec:algorithm}{Algorithms and Details for Methods}
\TOCSub{subsec:cd_baselines}{Contrastive Decoding Baselines}
\TOCSub{subsec:abc_algorithm}{ABC Algorithm}
\TOCNew
\TOCMain{sec:experimental_details}{Experimental Details}
\TOCSub{subsec:dataset}{Datasets}
\TOCSub{subsec:implementation_details}{Implementation Details}
\TOCSub{subsec:evaluation_protocol}{Evaluation Protocol}
\TOCSub{subsec:hyperparameter_search}{Hyperparameter Analysis}
\TOCNew
\TOCMain{sec:additional}{Additional Experiments and Analysis}
\TOCSub{subsec:attention_analysis}{Analysis of IAB}
\TOCSub{subsec:scmc_analysis}{Analysis of SCMC}
\TOCSub{subsec:computational_cost}{Computational Cost Analysis}
\TOCSub{subsec:qualitative_results}{Qualitative Results}
\TOCNew
\TOCMain{sec:discussions}{Discussions}
\TOCSub{subsec:limitations_futureworks}{Limitations and Future Works}
\TOCSub{subsec:broader_impacts}{Broader Impacts}
\vspace{1em}
\hrule
\vspace{1em}

\section{Algorithms and Details for Methods}
\label{sec:algorithm}

\subsection{Contrastive Decoding Baselines}
\label{subsec:cd_baselines}

\noindent\textbf{General Contrastive Decoding Formulation.}
Contrastive decoding ~\cite{li2023contrastive} adjusts the next-token distribution by contrasting an original prediction with one produced from a modality-perturbed branch. VCD ~\cite{leng2024mitigating} instantiates the modality-perturbed branch by perturbing the visual input, and subsequent AV-LLM methods follow the same template with modality-specific branches. 
Following the notation of Eq.~(1)--(2) in the main paper, let $\ell_t(y_t)$ denote the pre-softmax logit assigned to each candidate next token $y_t \in \mathcal{V}$, and let $\tilde{\ell}_t(y_t)$ denote the logit from the modality-perturbed branch. Contrastive decoding then computes $\hat{\ell}_t(y_t) = (1+\alpha)\ell_t(y_t) - \alpha\tilde{\ell}_t(y_t)$, where $\alpha > 0$ controls the contrastive strength. In this formulation, the branch-level difference $\ell_t-\tilde{\ell}_t$ is scaled by a single coefficient $\alpha$, so the entire prediction change induced by removing a modality is amplified or suppressed as a whole.

\noindent\textbf{Modality-Specific Branch Construction.}
Existing AV-LLM methods differ mainly in their branch construction and weighting. AVCD ~\cite{jung2026avcd} identifies less dominant modalities from the attention distribution, masks informative tokens in those modalities, and contrasts the intact and masked predictions, with an entropy-guided criterion that skips the contrast for high-confidence steps. MAD ~\cite{chung2026mad} instead estimates from the instruction whether audio, video, or both are required, and uses the resulting probabilities to weight several modality-specific branches. Both perform output-level logit corrections, and the branch construction determines which modality is removed, not whether the resulting prediction change corresponds to target modality evidence or non-target modality influence.

\noindent\textbf{Comparison with ABC.}
ABC differs in two respects. First, rather than scaling a branch-level difference as a whole, SCMC decomposes it by comparing branches that differ by a single modality, separating the prediction change induced by adding the target modality from that induced by adding the complementary non-target modality. This allows SCMC to restore target modality evidence while suppressing non-target modality influence during decoding. Second, whereas existing methods operate solely through output-level logit corrections, ABC additionally performs representation-level intervention through IAB to alleviate modality attention imbalance before decoding.

\subsection{ABC Algorithm}
\label{subsec:abc_algorithm}

\noindent\textbf{Notation.}
We briefly recall the notation defined in Section~3 of the main paper. We consider each modality $M \in \{a, v\}$ as the target modality and its complementary modality as the non-target modality. We denote the logits from the full audio-visual branch, the $M$-specific branch, and the text-only branch by $\mathrm{logit}_{vaq}$, $\mathrm{logit}_{Mq}$, and $\mathrm{logit}_{q}$, respectively. Comparing branches that differ by only one modality yields $\delta^{\mathrm{target}}_{M}$, the prediction change induced by adding the target modality to the text-only branch, and $\delta^{\mathrm{non\text{-}target}}_{M}$, the additional change induced by adding the complementary non-target modality (Eq.~3--4). The former should be restored when useful, whereas the latter should be suppressed when it interferes with target-modality reasoning. Their positive parts $\Delta^{+}_{M}$ and $\Delta^{-}_{M}$ (Eq.~7--8) are weighted by the correction weight $c_M = w_M r_M$ (Eq.~11), which combines the instruction-conditioned relevance factor $w_M$ with the branch confidence factor $r_M$.

\noindent\textbf{Overall Decoding Procedure.}
Given a video, audio, and a textual user instruction, the backbone first converts them into the token sequences $X_v$, $X_a$, and $X_q$ defined in Section~3.1 of the main paper. ABC first estimates the instruction-conditioned modality relevance factors
$w_a$ and $w_v$ using the modality self-assessment strategy of MAD~\cite{chung2026mad}, adapted to a two-way (audio/video) formulation. During this forward pass, IAB is applied using the same intervention as in the audio-visual branch. This pass is used only to estimate $w_M$, after which its key-value states are discarded.

ABC then constructs four decoding branches corresponding to $(X_v,X_a,X_q)$, $(X_v,X_q)$, $(X_a,X_q)$, and $(X_q)$, producing $\mathrm{logit}_{vaq}$, $\mathrm{logit}_{vq}$, $\mathrm{logit}_{aq}$, and $\mathrm{logit}_{q}$, respectively. During prefill, IAB is applied only to the branches containing visual tokens, while the remaining branches are left unchanged.

Generation proceeds autoregressively. At each decoding step, ABC computes corrected logits using SCMC from the current branch predictions, selects the next token by greedy decoding, and advances all branches with the selected token. Since the relevance factors are estimated only once whereas branch confidence is updated at every decoding step, the correction weight $c_M$ is updated at each decoding step.

\noindent\textbf{Implementation of IAB and SCMC.}
IAB is implemented as a forward hook on the key projection of each target transformer layer. During branch prefilling, the hook locates the visual and audio token spans from the known modality token counts of each backbone, computes the inter-modality shift from the token-averaged keys, and uniformly shifts the visual keys according to the attention balancing strategy described in the main paper. Since the visual-only branch contains no audio tokens, it reuses the inter-modality shift computed from the audio-visual branch so that both visual branches receive the same intervention. The hook is removed after branch prefilling, and no additional key modification is performed during autoregressive decoding. We apply IAB to layers $23$--$27$ with $\gamma=2.0$ for VideoLLaMA2-AV and to layers $29$--$31$ with $\gamma=0.7$ for video-SALMONN2+.

At each decoding step, SCMC computes the restoration and suppression terms from the modality-specific branches. Following the formulation in the main paper, the confidence factor is estimated from the prediction margin of each branch using the shared setting $(\tau,k)=(2.0,1.0)$, and is combined with the relevance factor to obtain the correction weight. The restoration and suppression terms are then weighted by the corresponding correction weights and added to the base audio-visual prediction to produce the final prediction.

\noindent\textbf{Algorithm Pseudocode.}
Algorithms~\ref{alg:iab} and~\ref{alg:abc} provide the pseudocode for IAB and the ABC decoding procedure.

\begin{algorithm}[!t]
\caption{Inter-Modality Attention Balancing (IAB)}
\label{alg:iab}
\begin{algorithmic}[1]
\REQUIRE Target layers $\mathcal{L}$, strength $\gamma$, keys $\mathbf{K}_A^{(l)},\mathbf{K}_V^{(l)}$
\ENSURE Shifted visual keys $\{\mathbf{K}_V^{(l)\prime}\}_{l\in\mathcal{L}}$
\STATE \textcolor{cyan}{\texttt{/* inter-modality shift */}}
\FOR{$l \in \mathcal{L}$}
    \IF{$\Delta\mathbf{K}^{(l)}$ not cached}
        \STATE $\Delta\mathbf{K}^{(l)} \leftarrow \bar{\mathbf{K}}_A^{(l)} - \bar{\mathbf{K}}_V^{(l)}$
        \COMMENT{Eq.~5, token-averaged keys}
        \STATE cache $\gamma\Delta\mathbf{K}^{(l)}$
        \COMMENT{reused by the $vq$ branch}
    \ENDIF
    \STATE \textcolor{cyan}{\texttt{/* uniform visual key shift */}}
    \STATE $\mathbf{K}_V^{(l)\prime} \leftarrow \mathbf{K}_V^{(l)} + \gamma\Delta\mathbf{K}^{(l)}$
    \COMMENT{Eq.~6}
\ENDFOR
\RETURN $\{\mathbf{K}_V^{(l)\prime}\}_{l\in\mathcal{L}}$
\end{algorithmic}
\end{algorithm}

\begin{algorithm}[!t]
\caption{Selective Cross-Modal Correction (SCMC)}
\label{alg:abc}
\begin{algorithmic}[1]
\REQUIRE Inputs $X_v, X_a, X_q$, modality query prompt $X_m$, AV-LLM $p_\theta$,
IAB $(\mathcal{L},\gamma)$, threshold $\tau$, sharpness $k$,
strengths $\alpha_{\mathrm{sup}},\alpha_{\mathrm{res}},\beta_{\mathrm{sup}},\beta_{\mathrm{res}}$,
branch inputs $X_{vaq}{=}(X_v,X_a,X_q)$, $X_{vq}{=}(X_v,X_q)$, $X_{aq}{=}(X_a,X_q)$, $X_q$
\ENSURE Output sequence $y$
\STATE $y \leftarrow \emptyset$
\STATE \textcolor{cyan}{\texttt{/* modality relevance */}}
\STATE $\boldsymbol{\ell}_m \leftarrow \mathrm{logit}_\theta(\cdot \mid X_v, X_a, X_q, X_m)$
\COMMENT{IAB applied}
\STATE $w_a, w_v \leftarrow \mathrm{softmax}\big(\boldsymbol{\ell}_m[\text{``audio''}], \boldsymbol{\ell}_m[\text{``video''}]\big)$
\STATE \textcolor{cyan}{\texttt{/* branch prefill */}}
\STATE $\boldsymbol{\ell}_{vaq}, \boldsymbol{\ell}_{vq}, \boldsymbol{\ell}_{aq}, \boldsymbol{\ell}_q \leftarrow \mathrm{logit}_\theta(\cdot \mid \cdot, y_{<t})$
\COMMENT{IAB on $vaq, vq$}
\WHILE{$\mathrm{EOS} \notin y$}
    \STATE \textcolor{cyan}{\texttt{/* correction weight */}}
    \STATE $z_M \leftarrow \ell_{Mq}^{[1]} - \ell_{Mq}^{[2]}$, \quad $M \in \{a, v\}$
    \COMMENT{Eq.~9}
    \STATE $r_M \leftarrow \sigma(k(z_M - \tau))$, \quad $c_M \leftarrow w_M r_M$
    \COMMENT{Eq.~10--11}
    \STATE \textcolor{cyan}{\texttt{/* restoration \& suppression */}}
    \STATE $\Delta_M^{+} \leftarrow \max(0, \boldsymbol{\ell}_{Mq} - \boldsymbol{\ell}_q)$
    \COMMENT{Eq.~3, 7}
    \STATE $\Delta_M^{-} \leftarrow \max(0, \boldsymbol{\ell}_{vaq} - \boldsymbol{\ell}_{Mq})$
    \COMMENT{Eq.~4, 8}
    \STATE \textcolor{cyan}{\texttt{/* SCMC decoding */}}
    \STATE $\boldsymbol{\ell}_{\mathrm{SCMC}} \leftarrow \boldsymbol{\ell}_{vaq} + c_a(\alpha_{\mathrm{res}}\Delta_a^{+} - \alpha_{\mathrm{sup}}\Delta_a^{-}) + c_v(\beta_{\mathrm{res}}\Delta_v^{+} - \beta_{\mathrm{sup}}\Delta_v^{-})$
    \COMMENT{Eq.~12}
    \STATE $\hat{y}_t \leftarrow \arg\max_{y_t \in \mathcal{V}} \boldsymbol{\ell}_{\mathrm{SCMC}}(y_t)$, \quad $y \leftarrow y \oplus \hat{y}_t$
    \STATE advance all branches with $\hat{y}_t$
    \COMMENT{update $\{\boldsymbol{\ell}_S\}$}
\ENDWHILE
\RETURN $y$
\end{algorithmic}
\end{algorithm}

\section{Experimental Details}
\label{sec:experimental_details}

\subsection{Datasets}
\label{subsec:dataset}

\noindent\textbf{MMA-Bench.} MMA-Bench \cite{chen2026some} evaluates whether audio-visual LLMs can correctly reason over the modality queried by the instruction when audio and visual inputs are either aligned or misaligned. We separately evaluate visual and audio reasoning under both conditions. The aligned setting measures modality-specific understanding when the two modalities provide consistent evidence, whereas the misaligned setting tests whether the model can follow the queried modality despite conflicting information from the other modality. The benchmark provides 762 aligned and 594 misaligned samples per prompt type, of which 692 aligned and 453 misaligned samples were available and are used for evaluation. All compared methods are evaluated on this identical subset.

\noindent\textbf{AVHBench.} AVHBench \cite{sung2025avhbench} is designed to
evaluate cross-modal hallucinations in audio-visual LLMs by examining whether
information from one modality induces unsupported predictions about another.
Following the tasks reported in the main paper, we evaluate audio-driven
video hallucination (1,136 QnA pairs), Video-driven Audio hallucination
(2,290 QnA pairs), and audio-visual captioning (1,106 captions). The first
two tasks assess directional cross-modal interference, whereas the captioning
task evaluates whether the model can generate descriptions grounded in both
audio and visual inputs.

\noindent\textbf{MUSIC-AVQA.} MUSIC-AVQA \cite{li2022learning} is an
audio-visual question-answering benchmark constructed from videos of musical
performances, whose test split contains 9,185 question-answer pairs. It
contains questions spanning audio, visual, and joint audio-visual information
and evaluates general scene understanding as well as spatial and temporal
reasoning. We use MUSIC-AVQA to assess whether ABC maintains general
audio-visual reasoning performance while mitigating cross-modal
hallucinations.

\subsection{Implementation Details}
\label{subsec:implementation_details}
\noindent\textbf{Models and Checkpoints.} We evaluated ABC on two widely used open-source AV-LLMs, VideoLLaMA2-AV ~\cite{cheng2024videollama} and video-SALMONN2+ ~\cite{tang2025video}, using their publicly available Hugging Face checkpoints: (1) VideoLLaMA2-AV: \textit{DAMO-NLP-SG/VideoLLaMA2.1-7B-AV}, and (2) video-SALMONN2+: \textit{tsinghua-ee/video-SALMONN2\_plus\_3B\_full}.

\noindent\textbf{Computing Environment.} All experiments were conducted on a single NVIDIA GeForce RTX 4090 GPU with an AMD EPYC Genoa 9224 CPU. Our software environment consisted of Ubuntu 22.04.5 LTS, Python 3.8.20, PyTorch 2.2.0 with CUDA 11.8, and Hugging Face Transformers 4.42.3.

\noindent\textbf{Baseline Implementations.} For AVCD~\cite{jung2026avcd} and MAD~\cite{chung2026mad}, we used their official publicly released implementations and adapted only the model-specific interfaces required for compatibility with the evaluated backbones. Their original decoding procedures were otherwise preserved. Unless otherwise stated, all baseline hyperparameters followed the configurations reported in the corresponding papers.

\subsection{Evaluation Protocol}
\label{subsec:evaluation_protocol}

\noindent\textbf{Generation Settings.}
All methods use the official checkpoints of each backbone without additional training. Responses are generated using greedy decoding. We set $\texttt{max\_new\_tokens}=5$ for multiple-choice and binary QnA benchmarks (MMA-Bench, AVHBench A$\rightarrow$ V and V$\rightarrow$ A) and $\texttt{max\_new\_tokens}=256$ for open-ended generation (AVHBench A-V Cap and MUSIC-AVQA). The IAB hyperparameters (intervention layers and $\gamma$) and the SCMC hyperparameters $(\tau, k)$ and $(\alpha_{\mathrm{sup}}, \alpha_{\mathrm{res}}, \beta_{\mathrm{sup}}, \beta_{\mathrm{res}})$ are fixed to the values described in Implementation Details.

\noindent\textbf{Evaluation Metrics.}
For MMA-Bench, we report answer accuracy separately for Visual Prompt and Audio Prompt under both Align and Misalign settings. For AVHBench, hallucination is evaluated by binary accuracy on Video-driven Audio hallucination (V$\rightarrow$A) and Audio-driven Video hallucination (A$\rightarrow$V). Audio-visual captioning (A-V Cap) performance is evaluated using GAVIE-A~\cite{sung2025avhbench}, which scores hallucination in the generated response on a 0--10 scale. We use GPT-4o-mini as the evaluator, following the original protocol. For MUSIC-AVQA, we report question answering accuracy over audio, visual, and audio-visual questions.

\noindent\textbf{Prompt Construction.}
The four branches correspond to audio-visual, video-only, audio-only, and text-only inputs, respectively. The multimodal branches prepend the corresponding modality token (\texttt{<video>} or \texttt{<audio>}), whereas the text-only branch contains only the instruction. All branches use the default system prompt provided by the official implementation. To estimate the modality relevance factors, an additional head branch appends the modality query prompt $X_m$, \texttt{"To answer this question, which modality is needed (audio or video):"}, to the user instruction in the form \texttt{"Question: \{instruction\}\textbackslash n\{X\_m\}"}.

\subsection{Hyperparameter Analysis}
\label{subsec:hyperparameter_search}

\begin{figure}[!t]
    \centering
    \begin{subfigure}[t]{0.505\linewidth}
        \centering
        \includegraphics[width=\linewidth]{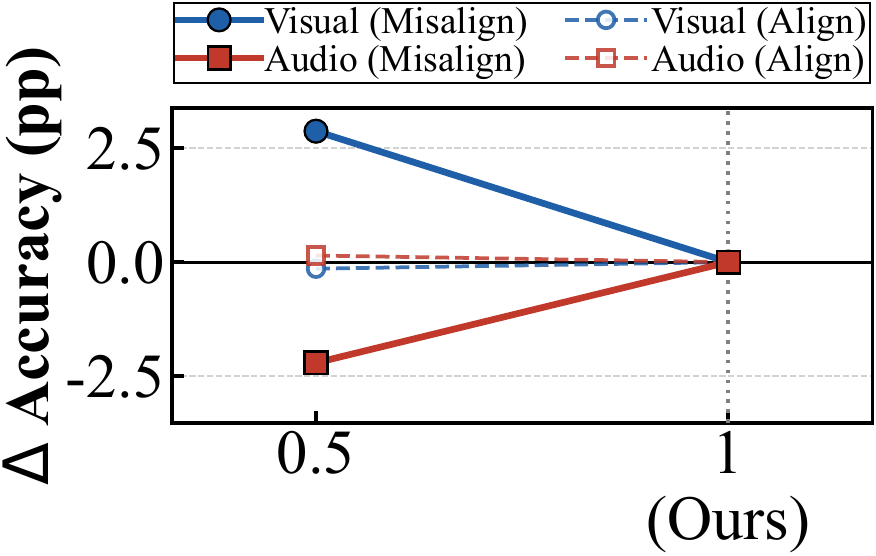}
        \caption{Effect of $\alpha_{\mathrm{sup}}$.}
        \label{fig:alpha_sup}
    \end{subfigure}
    \begin{subfigure}[t]{0.475\linewidth}
        \centering
        \includegraphics[width=\linewidth]{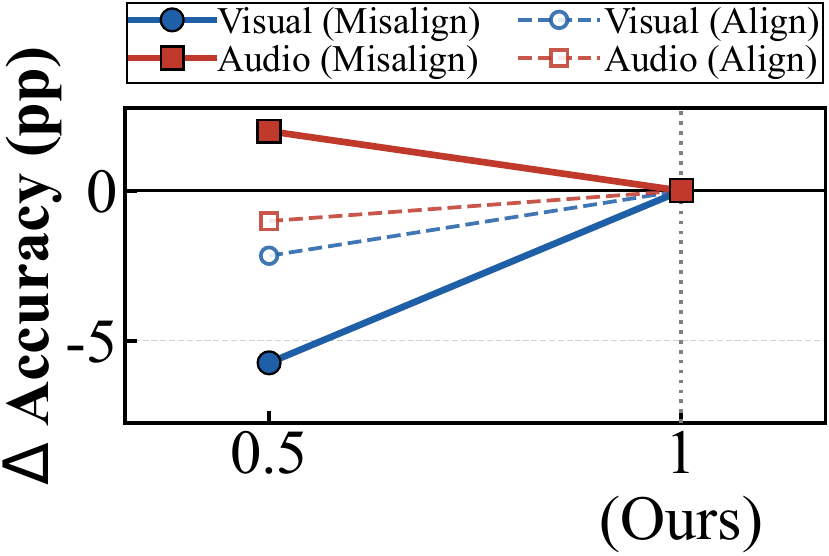}
        \caption{Effect of $\beta_{\mathrm{sup}}$.}
        \label{fig:beta_sup}
    \end{subfigure}\hfill
    
    \begin{subfigure}[t]{0.505\linewidth}
        \centering
        \includegraphics[width=\linewidth]{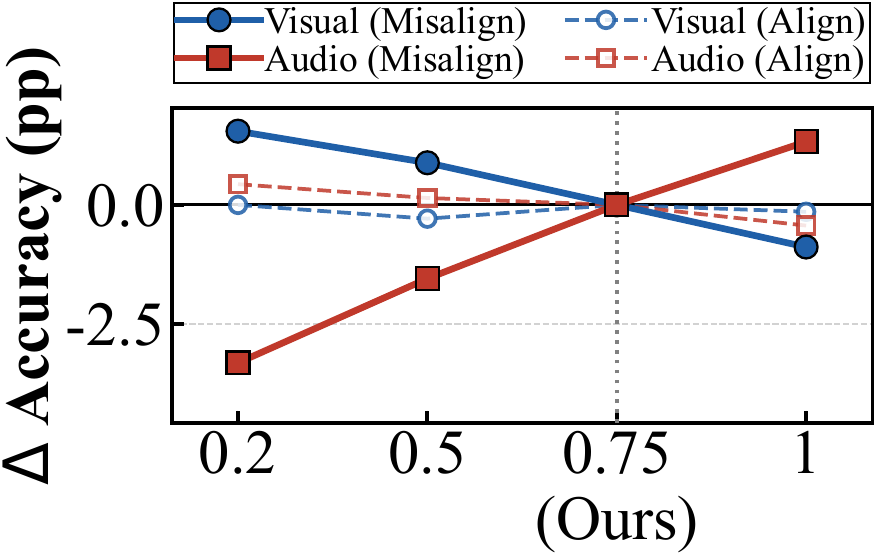}
        \caption{Effect of $\alpha_{\mathrm{res}}$.}
        \label{fig:alpha_res}
    \end{subfigure}
    \begin{subfigure}[t]{0.475\linewidth}
        \centering
        \includegraphics[width=\linewidth]{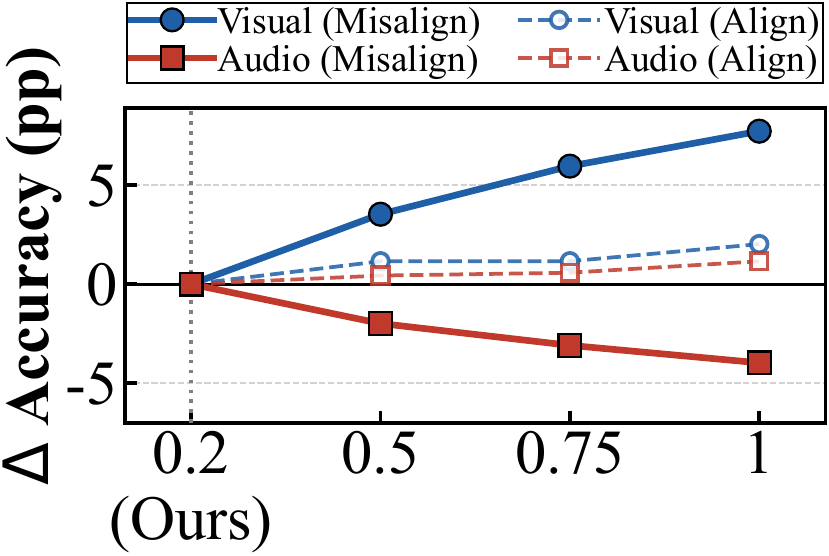}
        \caption{Effect of $\beta_{\mathrm{res}}$.}
        \label{fig:beta_res}
    \end{subfigure}\hfill

    \caption{Sensitivity of the SCMC coefficients on MMA-Bench using VideoLLaMA2-AV. Each subplot varies one coefficient, and the y-axis reports the average change in accuracy ($\Delta$ Accuracy, pp) over all combinations of the remaining coefficients. The coefficients have a larger effect under the misaligned settings than under the aligned settings.}
    \label{fig:hyperparameter}
\end{figure}

\noindent\textbf{Hyperparameter Selection.}
The SCMC coefficients are selected empirically through a grid search on MMA-Bench. 
For VideoLLaMA2-AV, we search $\alpha_{\mathrm{sup}}$ and $\beta_{\mathrm{sup}}$ over $\{0.5, 1.0\}$ and $\alpha_{\mathrm{res}}$ and $\beta_{\mathrm{res}}$ over $\{0.2, 0.5, 0.75, 1.0\}$, resulting in 64 coefficient combinations. 
For video-SALMONN2+, we search the suppression coefficients over $\{0.3, 0.6, 1.0\}$ and the restoration coefficients over $\{0.6, 1.0, 1.2\}$. 
The extended restoration range is motivated by the marginal gains observed as $\beta_{\mathrm{res}}$ increases to $1.0$.
Figure~\ref{fig:hyperparameter} summarizes the marginal effect of each coefficient for VideoLLaMA2-AV by averaging over all combinations of the remaining coefficients. 
As MMA-Bench provides no separate validation split, the final configuration is selected based on the average accuracy across its four settings. 
The selected configurations are used for AVHBench and MUSIC-AVQA without tuning.

\noindent\textbf{Sensitivity of SCMC Coefficients.}
To better understand the behavior of the SCMC coefficients, we perform a grid search over the suppression and restoration weights. We examine how each coefficient influences the relative contributions of the target and non-target modalities. Overall, the restoration coefficients are primarily associated with the contribution of the target modality. Increasing $\beta_{\mathrm{res}}$ is generally associated with higher accuracy on the visual prompt task, whereas increasing $\alpha_{\mathrm{res}}$ tends to improve accuracy on the audio prompt task. 
In contrast, the suppression coefficients primarily suppress the contribution of the non-target modality. Consequently, increasing $\alpha_{\mathrm{sup}}$ increases the relative contribution of the audio modality, while increasing $\beta_{\mathrm{sup}}$ increases that of the visual modality.
These trends suggest that the suppression and restoration terms play complementary roles in adjusting the relative influence of the two modalities during decoding.
The effects of the coefficients are more pronounced under the misaligned settings than under the aligned settings. Across the grid search, the aligned accuracies remain relatively stable, whereas the misaligned accuracies exhibit substantially larger variations. These observations are consistent with the design of SCMC, which aims to mitigate cross-modal interference when the two modalities provide conflicting evidence.

\noindent\textbf{Selected Values.}
Based on the above analysis, we select the following coefficients for each backbone. For VideoLLaMA2-AV, the selected coefficients are $(\alpha_{\mathrm{sup}}, \alpha_{\mathrm{res}}, \beta_{\mathrm{sup}}, \beta_{\mathrm{res}})=(1.0,\,0.75,\,1.0,\,0.2)$. For video-SALMONN2+, we use $(0.3,\,1.2,\,1.0,\,1.2)$. The selected coefficients differ between the two backbones, suggesting that the preferred operating point may depend on the backbone.

\section{Additional Experiments and Analysis}
\label{sec:additional}

\subsection{Analysis of IAB}
\label{subsec:attention_analysis}

\begin{table}[!t]
\centering
\setlength{\tabcolsep}{1.4mm}
\begin{tabular}{lccccc}
\specialrule{0.8pt}{0pt}{0.8pt}
\multirow{2}{*}{\textbf{Shift Direction}} &
\multicolumn{2}{c}{\textbf{Visual Prompt}} &
\multicolumn{2}{c}{\textbf{Audio Prompt}} &
\multirow{2}{*}{\textbf{Avg.}} \\
\cmidrule(lr){2-3} \cmidrule(lr){4-5}
& Align & Misalign & Align & Misalign & \\
\hline
No shift & 71.24 & 56.29 & 43.35 & 31.57 & 50.61 \\
Reverse  & 50.43 & 37.97 & 38.15 & 22.52 & 37.27 \\
Random  & 55.49 & 36.20 & 38.01 & 27.81 & 39.38 \\
\hline
\rowcolor{lightgray!40}
\textbf{ABC (Ours)}  & \textbf{81.94} & \textbf{63.58} & \textbf{47.83} & \textbf{35.76} & \textbf{57.28} \\
\specialrule{0.8pt}{0pt}{0.8pt}
\end{tabular}
\caption{Effect of the inter-modality shift direction in IAB on MMA-Bench using VideoLLaMA2-AV. All variants use the same intervention layers and strength, and differ only in the direction of the inter-modality shift. No shift denotes ABC without IAB. The best results are highlighted in bold.}
\label{tab:shift_direction}
\end{table}

\noindent\textbf{Effect of the Inter-Modality Shift Direction.}
IAB defines an inter-modality shift from the difference between the token-averaged audio and visual keys and applies this shift uniformly to all visual keys. To verify whether its effectiveness depends on the shift direction rather than the uniform key shift itself, we compare two variants while keeping the intervention layers and strength unchanged. The \textit{Reverse} variant applies the shift in the opposite direction, whereas the \textit{Random} variant replaces it with a random vector of the same norm. As shown in Table~\ref{tab:shift_direction}, both variants consistently underperform the proposed method across all evaluation tasks. These results suggest that the effectiveness of IAB is related to the direction of the inter-modality shift, rather than merely applying a uniform shift to the visual keys.

\begin{figure}[!t]
    \centering
    \begin{subfigure}{\columnwidth}
        \centering
        \includegraphics[width=\columnwidth]{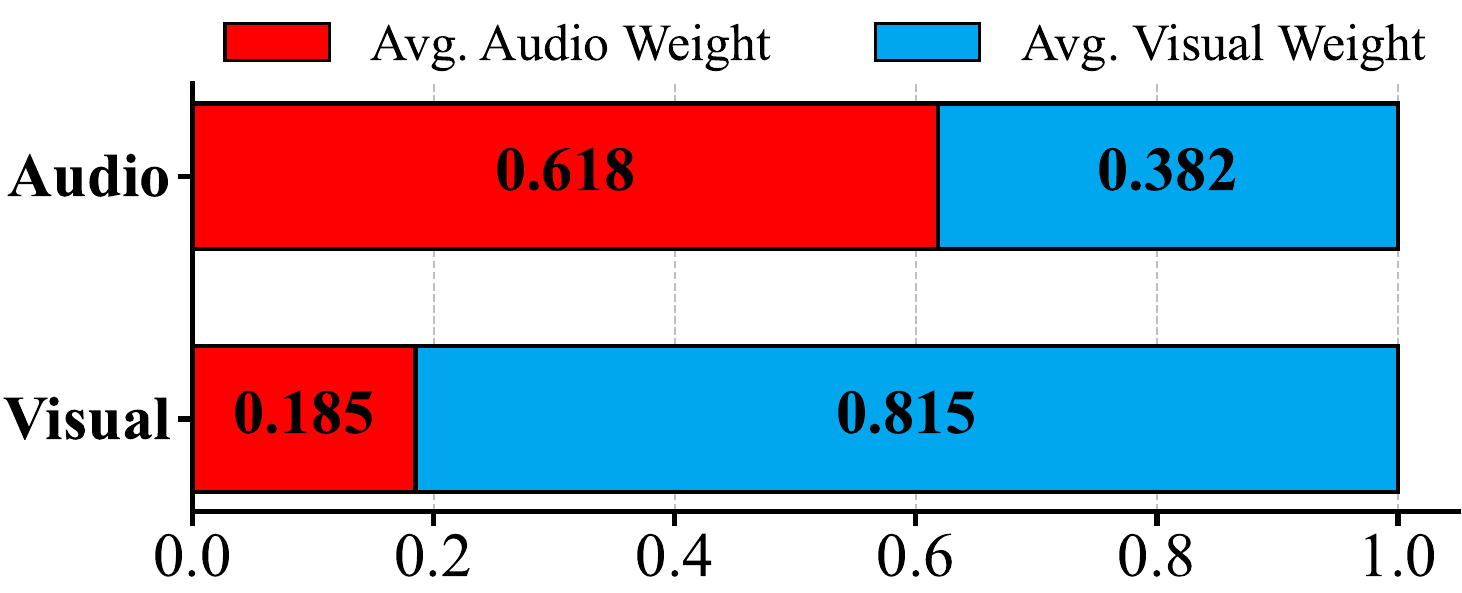}
        \caption{Instruction-conditioned relevance on MMA-Bench.}
        \label{fig:wM_dist_a}
    \end{subfigure}
        
    \begin{subfigure}{\columnwidth}
        \centering
        \includegraphics[width=\columnwidth]{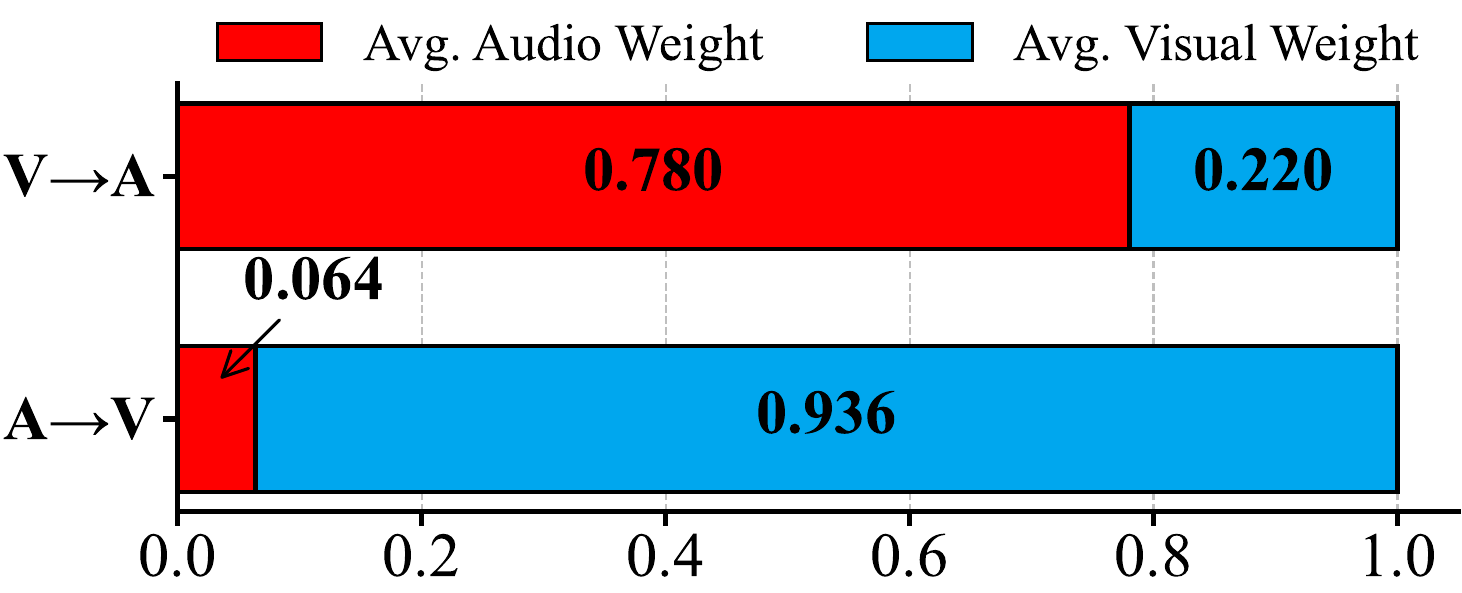}
        \caption{Instruction-conditioned relevance on the AVHBench cross-modal QnA tasks.}
        \label{fig:wM_dist_b}
    \end{subfigure}

    \begin{subfigure}{\columnwidth}
        \centering
        \includegraphics[width=\columnwidth]{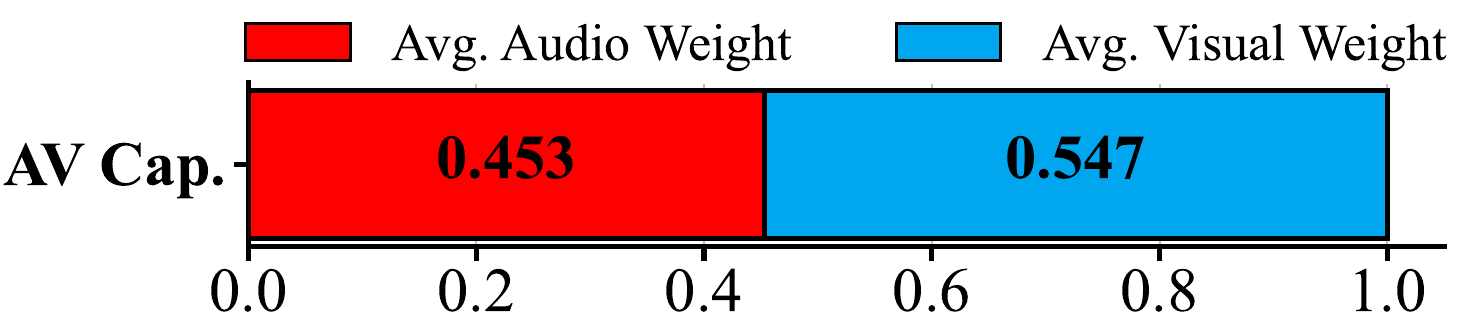}
        \caption{Instruction-conditioned relevance on AVHBench A-V Cap.}
        \label{fig:wM_dist_c}
    \end{subfigure}

    \caption{Instruction-conditioned modality relevance factor $w_M$ averaged over (a) MMA-Bench, (b) the AVHBench cross-modal QnA tasks, and (c) the AVHBench audio-visual captioning task. The modality-specific tasks assign greater relevance to the queried modality, whereas the captioning task exhibits nearly balanced relevance between the audio and visual modalities.}
    \label{fig:wM_dist}
\end{figure}

\noindent\textbf{Generalization Across Backbones.}
To evaluate whether IAB consistently shifts the visual-to-audio attention ratio under a different backbone, we repeat the same analysis on video-SALMONN2+. Applying IAB to the intervened layers ($29$--$31$) with $\gamma=0.7$ reduces the average visual-to-audio attention ratio from $7.63$ to $7.32$, corresponding to a relative reduction of $4.1\%$. Although the reduction is smaller than that observed on VideoLLaMA2-AV, this is because video-SALMONN2+ uses a smaller intervention strength. Overall, IAB reduces the visual-to-audio attention ratio across both backbones, while the magnitude of the reduction depends on the backbone and intervention strength.

\noindent\textbf{Effect of Audio Reference in the Visual-Only Branch.}
To examine potential audio-information leakage through the reused IAB shift, we compare the input-specific audio reference with a fixed reference computed from AVHBench.
On misaligned MMA-Bench samples, the mean probabilities assigned to audio answers by the visual-only branch are 0.320\% and 0.328\%, respectively.
The negligible difference suggests that reusing the input-specific shift does not introduce a substantial audio-answer bias in this setting.

\subsection{Analysis of SCMC}
\label{subsec:scmc_analysis}
\noindent\textbf{Distribution of Modality Relevance.}
We analyze the instruction-conditioned modality relevance factor $w_M$, which determines the contribution of each modality-specific correction in SCMC. Figures~\ref{fig:wM_dist_a} and~\ref{fig:wM_dist_b} show the estimated modality relevance factors on MMA-Bench and AVHBench, respectively. Across both benchmarks, the estimated relevance factors place greater weight on the modality specified by the user instruction. These results suggest that the modality self-assessment strategy provides relevance estimates that are consistent with the instruction, allowing SCMC to adaptively weight the restoration and suppression terms according to the target modality during decoding. Figure~\ref{fig:wM_dist_c} further shows the estimated modality relevance factors on the AVHBench audio-visual captioning task. Unlike the modality-specific tasks, the estimated relevance factors are nearly balanced between the audio and visual modalities. This observation is consistent with the multimodality of the captioning task, where both modalities contribute to generating comprehensive audio-visual descriptions.

\begin{figure}[!t]
    \centering
    \includegraphics[width=0.7\columnwidth]{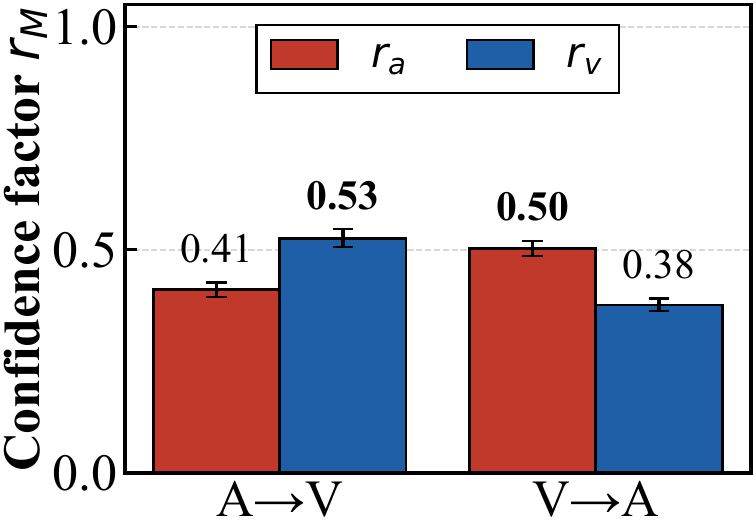}
    \caption{Branch confidence factor $r_M$ on AVHBench. The instruction queries the visual modality in Audio-driven Video Hallucination (A$\rightarrow$V) and the audio modality in Video-driven Audio Hallucination (V$\rightarrow$A). In both tasks, the target modality branch exhibits a higher confidence factor than the non-target-modality branch.}
    \label{fig:rM_by_task}
\end{figure}

\begin{table}[!t]
\centering
\begin{tabular}{lcc}
\specialrule{0.8pt}{0pt}{0.8pt}
\multirow{2}{*}{\textbf{Task}} &
\multicolumn{2}{c}{\textbf{Prediction}} \\
\cmidrule(lr){2-3}
&Correct & Incorrect \\
\hline
A $\rightarrow$ V  & 0.537  & 0.492  \\
V $\rightarrow$ A   & 0.529 & 0.376  \\
\specialrule{0.8pt}{0pt}{0.8pt}
\end{tabular}
\caption{Branch confidence factor $r_M$ of the target modality branch on AVHBench, grouped by whether the prediction is correct. The target modality is the visual modality in A$\rightarrow$V and the audio modality in V$\rightarrow$A. In both tasks, the confidence factor is lower on incorrect predictions.}
\label{tab:rM_avhbench}
\end{table}

\begin{figure*}[t]
\centering

\begin{subfigure}[t]{0.38\textwidth}
    \centering
    \includegraphics[width=\linewidth]{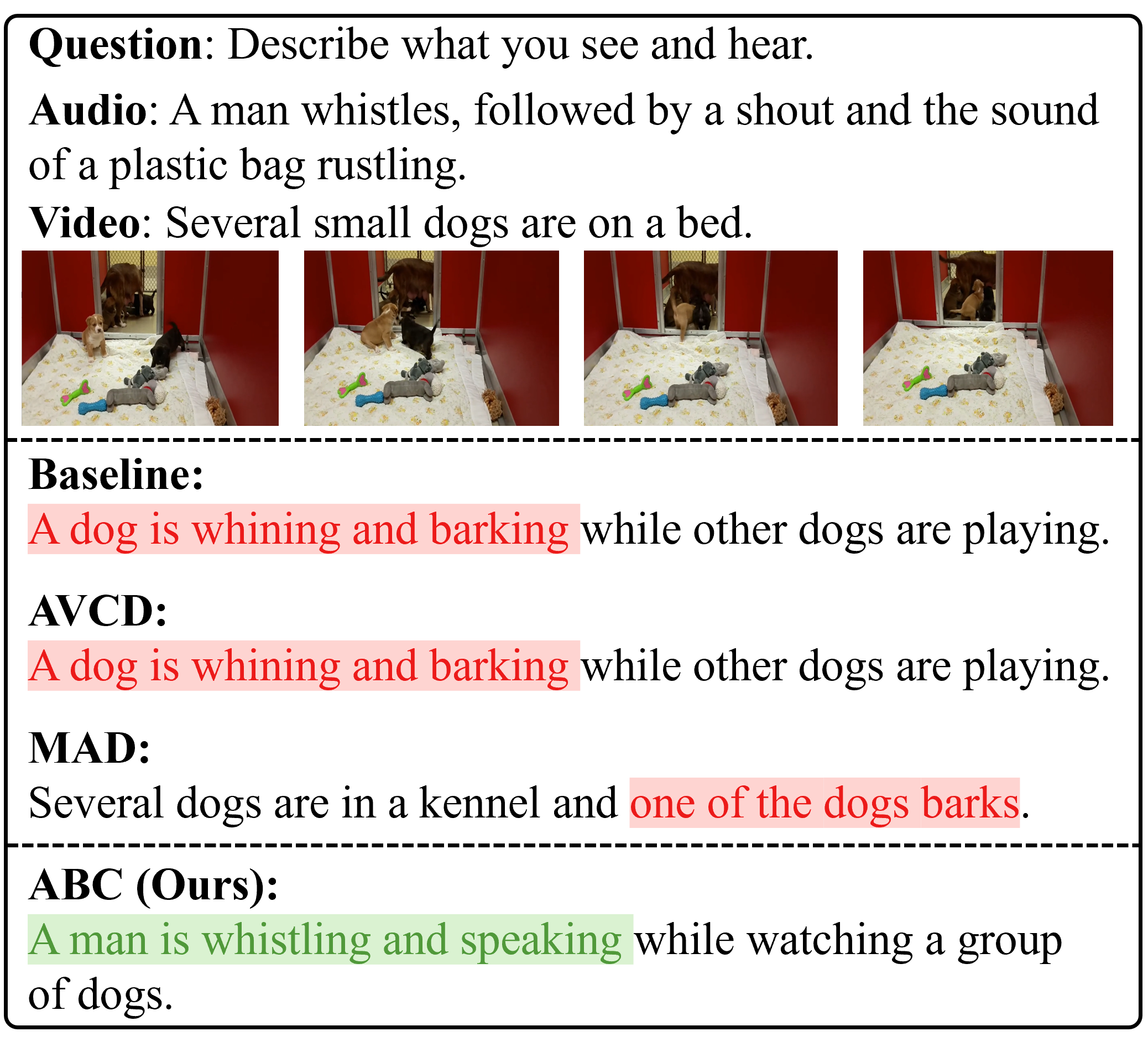}
    \caption{Video-driven Audio Hallucination case.}
    \label{fig:llama_v-a_1}
\end{subfigure}
\hfill
\begin{subfigure}[t]{0.6\textwidth}
    \centering
    \includegraphics[width=\linewidth]{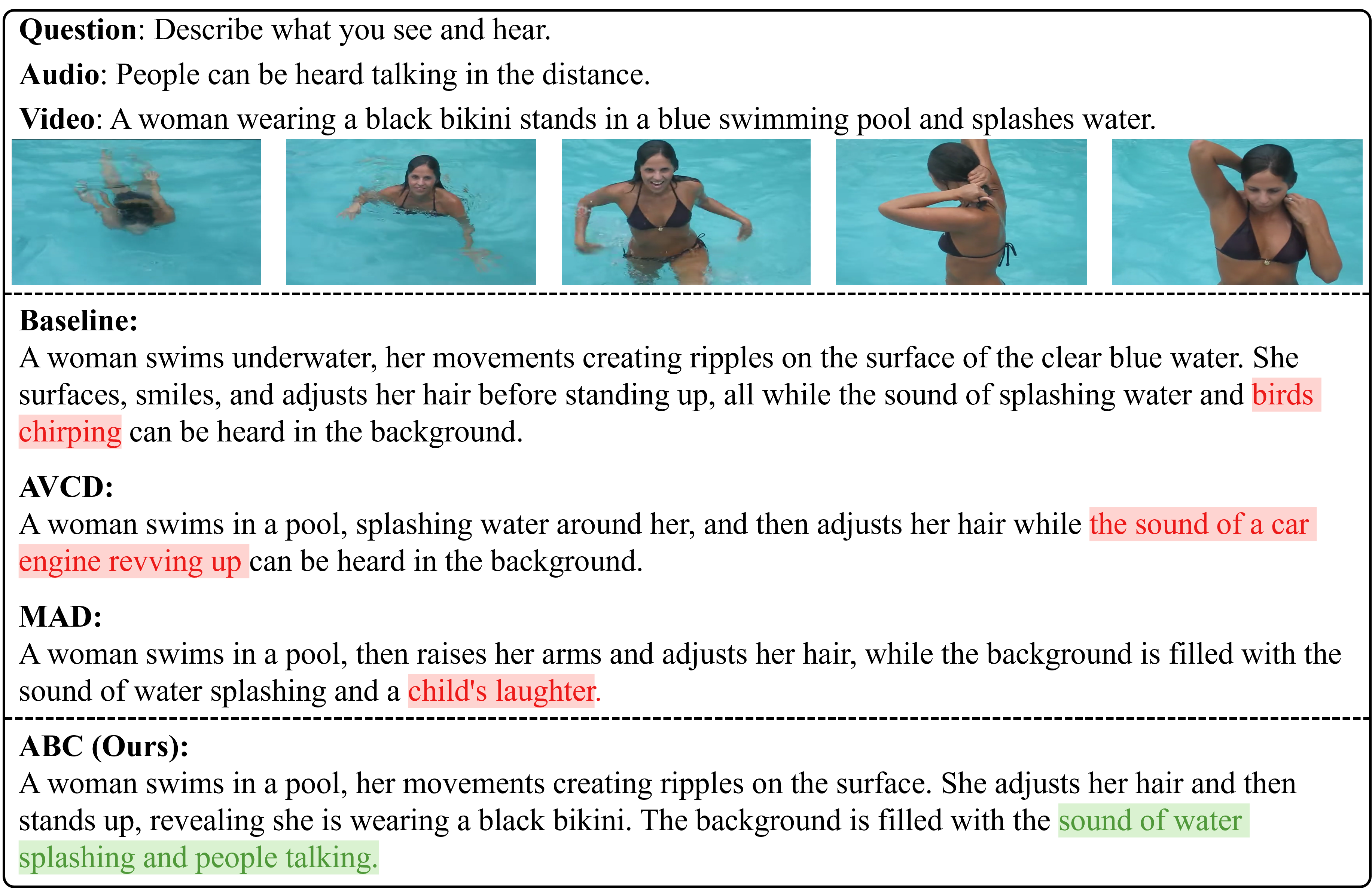}
    \caption{Video-driven Audio Hallucination case.}
    \label{fig:sal_v-a_1}
\end{subfigure}

\vspace{1em}

\begin{subfigure}[t]{0.38\textwidth}
    \centering
    \includegraphics[width=\linewidth]{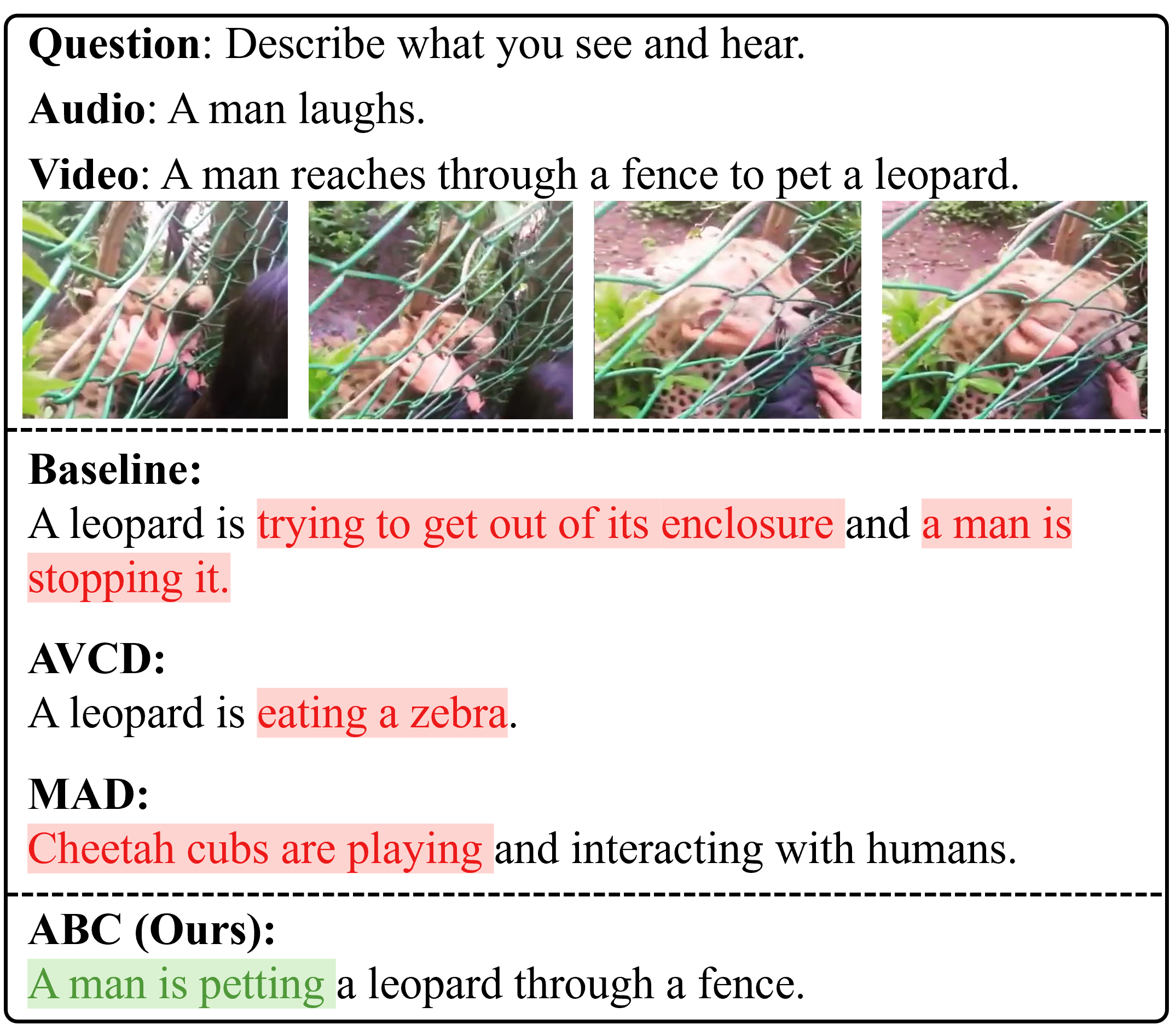}
    \caption{Audio-driven Video Hallucination case.}
    \label{fig:llama_a-v_1}
\end{subfigure}
\hfill
\begin{subfigure}[t]{0.6\textwidth}
    \centering
    \includegraphics[width=\linewidth]{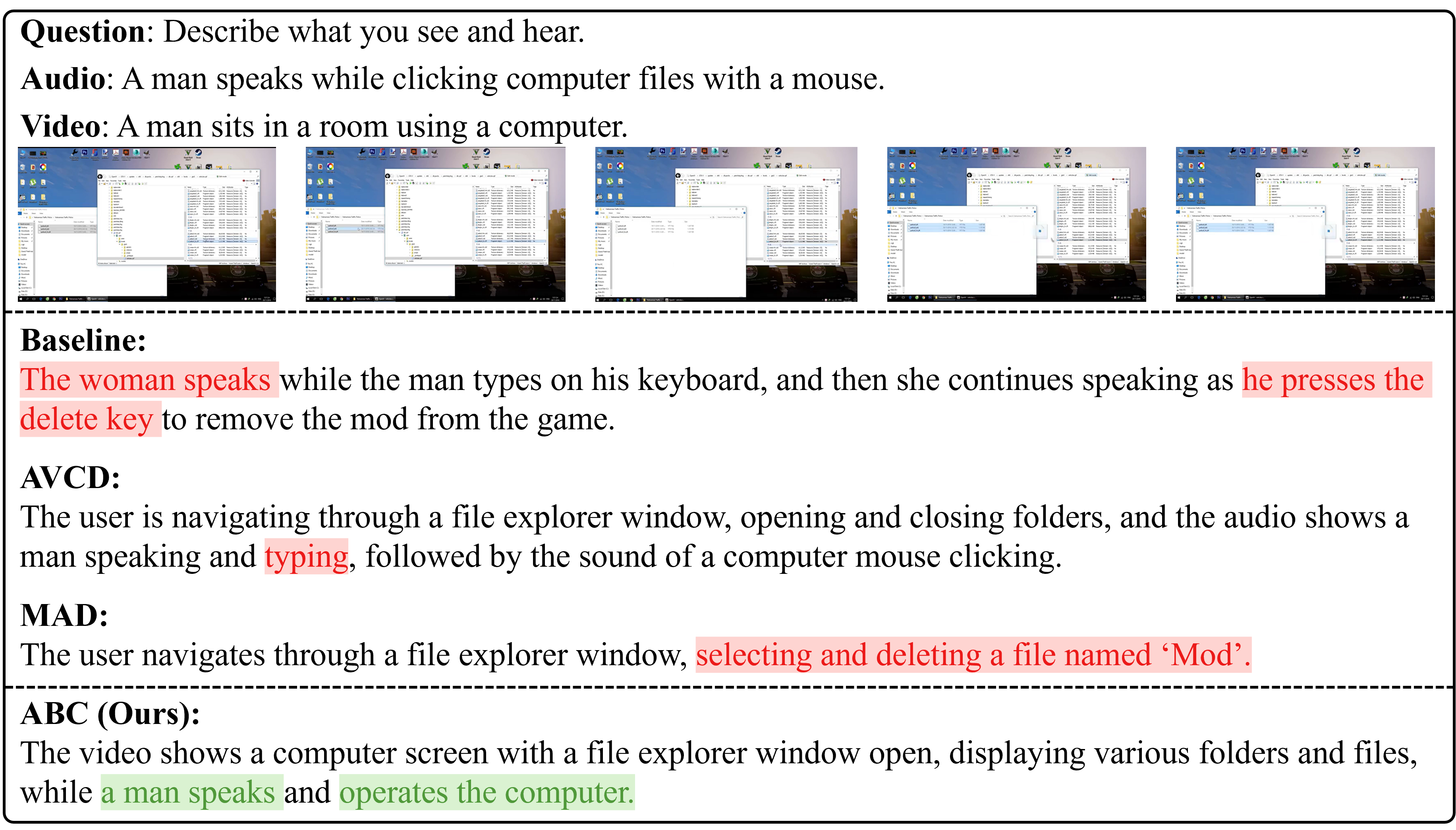}
    \caption{Audio-driven Video Hallucination case.}
    \label{fig:sal_a-v_1}
\end{subfigure}

\vspace{0.5em}

\caption{Qualitative examples from the AVHBench audio-visual captioning task using VideoLLaMA2-AV (left) and video-SALMONN2+ (right). Hallucinated and correct outputs are highlighted in red and green, respectively.}
\label{fig:qualitative_examples}
\end{figure*}

\noindent\textbf{Analysis of the Branch Confidence Factor.}
We next examine the branch confidence factor $r_M$, which adjusts the correction strength in SCMC. Unlike the instruction-conditioned relevance factor $w_M$, which is estimated once from the instruction, $r_M$ is computed at each decoding step from the prediction margin of each modality-specific branch. Figure~\ref{fig:rM_by_task} shows that, for the same branch, $r_a$ is higher when audio is the target modality, whereas $r_v$ is higher when the visual modality is the target. Within each task, the target-modality branch also tends to exhibit a higher confidence factor than the non-target-modality branch.
These observations are consistent with the instruction-conditioned relevance factor, even though $r_M$ is computed independently from the branch prediction margins rather than from the instruction itself.

To further examine the behavior of $r_M$, we divide the samples into prediction-correct and prediction-incorrect groups. As shown in Table~\ref{tab:rM_avhbench}, the target modality branch generally exhibits a higher confidence factor for prediction-correct samples than for prediction-incorrect samples in both tasks. This observation suggests that the confidence factor may serve as a proxy for branch-level prediction reliability when modulating the correction strength in SCMC.

\begin{table}[!t]
    \centering
    \setlength{\tabcolsep}{1.5mm}
    \begin{tabular}{lcc}
        \specialrule{0.8pt}{0pt}{0.8pt}
        \textbf{Method} &
        \textbf{MMA-Bench} &
        \textbf{AVHBench QA} \\
        \midrule
        Base                  & 44.10 & 79.12 \\
        Majority Voting       & 43.28 & 76.38 \\
        Four-Branch Averaging & 48.35 & 76.06 \\
        \midrule
        \rowcolor{lightgray!40}
        \textbf{ABC (Ours)} &
        \textbf{57.28} & \textbf{81.17} \\
        \specialrule{0.8pt}{0pt}{0.8pt}
    \end{tabular}
    \caption{Comparison with ensemble baselines on MMA-Bench and AVHBench using VideoLLaMA2-AV. The best results are highlighted in bold.}
    \label{tab:ensemble}
\end{table}

\noindent\textbf{Comparison with Ensemble Baselines.}
To examine whether the improvements of ABC arise simply from combining multiple predictions, we compare ABC with two ensemble baselines: majority voting over four temperature-sampled outputs and logit averaging over the four IAB-adjusted branches used in SCMC.
As shown in Table~\ref{tab:ensemble}, ABC outperforms both ensemble baselines on MMA-Bench and AVHBench.
These results support the effectiveness of selectively restoring and suppressing modality-specific signals, rather than simply aggregating branch predictions.

\subsection{Computational Cost Analysis}
\label{subsec:computational_cost}

Table~\ref{tab:compute_cost} summarizes the computational cost of the compared decoding methods. Although ABC extends MAD by incorporating the additional IAB computation, the measured latency, throughput, and peak GPU memory remain comparable to those of MAD. In particular, the latency difference is within the observed measurement variation, suggesting that incorporating IAB introduces little practical overhead in our implementation.

\begin{table}[!t]
\centering
\setlength{\tabcolsep}{1.0mm}
\begin{tabular}{lccc}
\specialrule{0.8pt}{0pt}{0.8pt}
\multirow[c]{2}{*}{\textbf{Method}} &
\textbf{Latency}$\downarrow$ &
\textbf{Throughput}$\uparrow$ &
\textbf{GPU Mem.}$\downarrow$ \\
& (ms/sample) & (samples/s) & (GB) \\
\hline
Base & \phantom{0}551.9\,{\scriptsize$\pm$\,170.8} & 1.756 & 19.10 \\
AVCD & 2307.8\,{\scriptsize$\pm$\,936.2} & 0.419 & 17.83 \\
MAD  & 1548.0\,{\scriptsize$\pm$\,224.5} & 0.638 & 22.01 \\
\hline
\rowcolor{lightgray!40}
{ABC (Ours)} & 1553.2\,{\scriptsize$\pm$\,237.9} & 0.635 & 21.88 \\
\specialrule{0.8pt}{0pt}{0.8pt}
\end{tabular}
\caption{Inference efficiency on VideoLLaMA2-AV measured on 100 randomly selected MMA-Bench samples. Latency is reported as mean $\pm$ standard deviation per sample. Throughput is measured end-to-end, and GPU memory denotes the peak allocation. Lower latency and GPU memory and higher throughput are preferred.}
\label{tab:compute_cost}
\end{table}

\subsection{Qualitative Results}
\label{subsec:qualitative_results}

Figure~\ref{fig:qualitative_examples} presents qualitative examples from the AVHBench audio-visual captioning task using VideoLLaMA2-AV and video-SALMONN2+. For each backbone, we show one Video-driven Audio Hallucination case and one Audio-driven Video Hallucination case. In the Video-driven Audio Hallucination examples, the baseline models generate sounds that are plausible given the visual scene but are not supported by the audio, such as describing barking dogs, birds chirping, or a child's laughter despite the absence of these sounds. In the Audio-driven Video Hallucination examples, the models similarly introduce visual objects or events that are not present in the video, for example describing a person eating a zebra or deleting a file based solely on the accompanying audio. In contrast, ABC produces captions that remain more consistent with the observed audio-visual evidence, correctly describing the audible whistling, splashing water, a person petting a cheetah, and a person speaking while using a computer without introducing unsupported details. These examples illustrate that selectively suppressing non-target modality influence during decoding reduces both video-driven audio hallucinations and Audio-driven video hallucinations in open-ended audio-visual captioning.

\section{Discussions}
\label{sec:discussions}

\subsection{Limitations and Future Works}
\label{subsec:limitations_futureworks}
Although ABC effectively mitigates cross-modal hallucinations without additional training, SCMC requires multiple modality-specific decoding branches, resulting in additional inference cost than standard decoding. Moreover, its adaptive correction depends on the estimated relevance and confidence of each modality branch. These estimates may be less reliable for ambiguous instructions or questions requiring tightly coupled audio-visual reasoning, potentially leading to insufficient or unnecessary correction. Future work will investigate efficient branch selection and more robust relevance estimation to reduce inference cost while preserving performance on complex audio-visual tasks.

\subsection{Broader Impacts}
\label{subsec:broader_impacts}

\noindent\textbf{Positive Impacts.} Audio-visual LLMs can support applications such as assistive technologies, educational tools, multimedia understanding, content accessibility, and human-computer interaction. By balancing cross-modal attention and selectively restoring task-relevant evidence while suppressing non-target modality interference, ABC may improve the reliability of AV-LLM outputs, particularly when audio and visual inputs are conflicting or semantically misaligned. Moreover, its training-free design enables integration with existing AV-LLMs without additional model training or parameter updates.

\noindent\textbf{Potential Risks.} Although ABC mitigates cross-modal hallucinations, it does not guarantee that every generated response is factually correct. Inappropriate use of AV-LLMs may therefore still produce misleading information, particularly in applications where users rely heavily on generated descriptions or answers. Real-world deployment should be accompanied by application-specific evaluation, appropriate human oversight, and clear communication of the model's remaining uncertainty.

\end{document}